\RequirePackage{fix-cm}
\RequirePackage{silence}
\PassOptionsToPackage{dvipsnames,table}{xcolor}
\PassOptionsToPackage{headheight=32pt}{geometry}
\documentclass{jingdong}

\usepackage{graphicx}
\usepackage{amsmath}
\usepackage{amssymb}
\usepackage{bm}
\usepackage{booktabs}
\usepackage{multirow}
\usepackage{makecell}
\usepackage{xspace}
\usepackage[dvipsnames,table]{xcolor}
\usepackage{colortbl}
\usepackage{adjustbox}
\usepackage{pifont}
\usepackage{enumitem}

\newcommand{\ours}{PVGT\xspace}
\newcommand{\vggto}{VGGT-$\Omega$\xspace}
\newcommand{\ftbase}{VGGT-$\Omega$-FT\xspace}
\newcommand{\fbhard}{MatchInj-hard\xspace}
\newcommand{\fbsoft}{MatchInj-soft\xspace}
\newcommand{\mvs}{MVS-Synth\xspace}
\newcommand{\blended}{BlendedMVS\xspace}
\newcommand{\tartan}{TartanAir\xspace}

\providecommand{\ie}{\emph{i.e.}\xspace}
\providecommand{\eg}{\emph{e.g.}\xspace}
\newcommand{\px}{\,px\xspace}
\newcommand{\dg}{\ensuremath{^\circ}\xspace}
\newcommand{\ci}[2]{\,[$#1$,\,$#2$]}

\newcommand{\bestc}[1]{\textbf{#1}}
\newcommand{\scnd}[1]{\underline{#1}}
\makeatletter
\newcommand{\pvgtRowBackground}[1]{%
  \noalign{%
    \begingroup
    \color{#1}%
    \hrule height\ht\@arstrutbox depth\dp\@arstrutbox
    \kern-\dimexpr\ht\@arstrutbox+\dp\@arstrutbox\relax
    \endgroup
  }%
}
\makeatother
\newcommand{\oursrow}{\pvgtRowBackground{orange!10}}

\renewcommand{\paragraph}[1]{\par\addvspace{0.35em}\indent\textbf{#1}\hspace{0.4em}}

\setcitestyle{numbers,square,sort&compress}
\usepackage{wrapfig,needspace,tabularx}

\newlength{\pvgtWrapSideSep}
\newlength{\pvgtWrapVerticalSep}
\AtBeginEnvironment{wrapfigure}{\setlength{\intextsep}{\pvgtWrapVerticalSep}}
\AtBeginEnvironment{wraptable}{\setlength{\intextsep}{\pvgtWrapVerticalSep}}

\DeclareFontShape{T1}{bytesans}{b}{n}{<-> ./jingdong/bytesans}{}
\pdfmapline{+JINGDONGLangZhengTi2-Bold < jingdong/JINGDONGLangZhengTi2-Bold.ttf < jingdong/JINGDONGLangZhengTi2.enc}
\DeclareFontFamily{T1}{jdlangzhengtiregular}{}
\DeclareFontShape{T1}{jdlangzhengtiregular}{m}{n}{<-> s*[1] jingdong/JINGDONGLangZhengTi2-Regular}{}
\DeclareFontShape{T1}{jdlangzhengtiregular}{b}{n}{<-> s*[1] jingdong/JINGDONGLangZhengTi2-Bold}{}
\DeclareFontShape{T1}{jdlangzhengtiregular}{bx}{n}{<-> s*[1] jingdong/JINGDONGLangZhengTi2-Bold}{}
\pdfmapline{+JINGDONGLangZhengTi2-Regular < jingdong/JINGDONGLangZhengTi2-Regular.ttf < jingdong/JINGDONGLangZhengTi2.enc}

\DeclareCaptionFont{pvgtcaption}{\fontsize{9}{11}\selectfont}
\newcommand{\pvgtTableFont}{%
  \fontfamily{jdlangzhengtiregular}\fontsize{8}{10}\selectfont
  \renewcommand{\arraystretch}{1.12}%
  \renewcommand{\textbf}[1]{{\bfseries ##1}}%
  \let\emph\textbf
}
\newenvironment{pvgtinlineFigure}{%
  \par\addvspace{8pt plus 2pt minus 1pt}\noindent
  \begin{minipage}{\linewidth}\captionsetup{type=figure}%
}{%
  \end{minipage}\par\addvspace{6pt plus 1pt minus 1pt}%
}

\titlespacing*{\section}{0pt}{15pt plus 2pt minus 2pt}{6pt plus 1pt minus 1pt}
\titlespacing*{\subsection}{0pt}{11pt plus 2pt minus 1pt}{5pt plus 1pt minus 1pt}
\AtBeginDocument{%
  \setlength{\parskip}{5pt plus 1pt minus 1pt}%
  \setlength{\parfillskip}{0pt plus .43\linewidth}%
  \tolerance=650 \emergencystretch=1.5em
  \setlength{\bibsep}{3pt plus 1pt minus 1pt}%
  \clubpenalty=6000 \widowpenalty=6000 \displaywidowpenalty=5000
  \setlength{\textfloatsep}{12pt plus 3pt minus 3pt}%
  \setlength{\floatsep}{11pt plus 3pt minus 2pt}%
  \setlength{\intextsep}{10pt plus 3pt minus 2pt}%
}
\makeatletter
\patchcmd{\WF@putfigmaybe}
  {\@tempdima\wd\WF@box}
  {
   \let\intextsep\pvgtWrapVerticalSep
   \@tempdima\wd\WF@box}
  {}{\PackageError{pvgt-layout}{Could not set wrapfig spacing}{}}
\makeatother

\crefname{figure}{Fig.}{Figs.}
\crefname{table}{Tab.}{Tabs.}
\crefname{section}{Sec.}{Secs.}
\crefname{subsection}{Sec.}{Secs.}
\crefname{equation}{Eq.}{Eqs.}
\crefname{appendix}{Appendix}{Appendices}
\crefname{subappendix}{Appendix}{Appendices}
\Crefname{figure}{Fig.}{Figs.}
\Crefname{table}{Tab.}{Tabs.}
\Crefname{section}{Sec.}{Secs.}
\Crefname{subsection}{Sec.}{Secs.}
\Crefname{equation}{Eq.}{Eqs.}

\title{\fontfamily{bytesans}\selectfont PVGT: Pixel-Aware Visual Geometry Transformer for \mbox{Feed-Forward 3D Reconstruction}}

\author[1,2]{\normalsize{Yijing Guo}}
\author[1]{\normalsize{Yujiao Shi}}
\author[2,3\dagger]{\normalsize{Xuying Zhang}}
\author[3,2]{\normalsize{Modi Jin}}
\author[2]{\normalsize{Haoran Li}}
\author[4,2]{\normalsize{Yanwen Ma}}
\author[3]{\normalsize{\mbox{Ming-Ming Cheng}}}
\author[2\ddagger]{\normalsize{Haoyang Huang}}
\author[2]{\normalsize{Nan Duan}}

\affiliation{\small{$^1$ShanghaiTech University}}
\affiliation{\small{$^2$Joy Future Academy, JD}}
\affiliation{\small{$^3$Nankai University}}
\affiliation{\small{$^4$Beihang University}}
\contribution[\ddagger]{Project Lead}
\contribution[\dagger]{Corresponding author}

\hypersetup{
  pdftitle={PVGT: Pixel-Aware Visual Geometry Transformer for Feed-Forward 3D Reconstruction},
  pdfauthor={Yijing Guo, Yujiao Shi, Xuying Zhang, Modi Jin, Haoran Li, Yanwen Ma, Ming-Ming Cheng, Haoyang Huang, Nan Duan}
}

\abstract{Feed-forward 3D reconstruction models have made remarkable progress in recovering camera poses and dense geometry from unposed images.
However, achieving fine-grained geometric consistency across views remains challenging because multi-view interactions predominantly operate on patch-level representations.
We find that simply enlarging the same images by bicubic interpolation reduces depth errors near geometric boundaries, suggesting that patch-level attention underuses pixel-level cues already present in the input.
Moreover, refining intermediate 2D matches with these fine-grained cues, as in coarse-to-fine matchers, does not consistently improve reconstruction, even when the matches become more accurate.
Motivated by these observations, we propose PVGT, a Pixel-Aware Visual Geometry Transformer that couples a full-resolution pixel stream directly to cross-view attention without enlarging the input or increasing the global token count.
Within each patch, PVGT repurposes existing attention heads as spatially anchored channels, pairing each sub-patch cell with one head for bidirectional exchange, in which cell features modulate queries, keys, and values while attention outputs update the cells with cross-view context.
Extensive experiments demonstrate that PVGT achieves new state-of-the-art overall performance in both pose and depth across six benchmark datasets,
raising mean pose AUC@3\dg{} from 46.5 to 51.5 and reducing mean depth AbsRel from 0.063 to 0.037 over its \vggto{} counterpart with only 0.8\% additional parameters.
We also transfer the core design to DA3, improving its mean pose AUC@3\dg{} from 45.9 to 48.8.
Code will be available at \url{https://github.com/YijingGuo-June/PVGT}.
}

\renewcommand{\jingdongteaser}{\begin{pvgtinlineFigure}
\centering
\vspace{3pt}
\includegraphics[width=\linewidth]{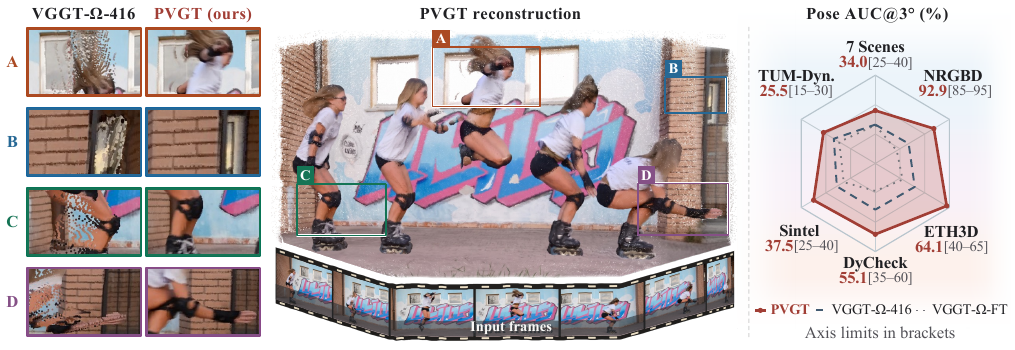} \vspace{3pt}
\caption{\textbf{\ours reconstructs accurate camera poses and fine-grained 3D geometry from unposed images.}
\emph{Left:} zoomed regions A--D reconstructed by \ours and the \vggto{} counterpart.
Throughout, \vggto{} denotes the official 1B 416-Reproduction checkpoint.
\emph{Center:} \ours point cloud from the input frames of a held-out dynamic sequence.
\emph{Right:} pose AUC@3\dg of \ours, \vggto{}, and \ftbase on six evaluation datasets, with axis limits in brackets.}
\label{fig:teaser}
\end{pvgtinlineFigure}
}

\begin{document}
\maketitle
\vspace{-8pt}

\section{Introduction}
\label{sec:intro}

Feed-forward 3D reconstruction models such as DUSt3R~\cite{wang2024dust3r}, MASt3R~\cite{leroy2024mast3r}, VGGT~\cite{wang2025vggt}, and their successors recover camera poses and dense scene geometry directly from unposed images within a single network~\cite{wang2025pi3,lin2025da3,wang2026vggtomega}.
While these models generalize well across diverse scenes, their fine-grained geometric precision often falls short, even on simple structures.
Ideally, a flat indoor wall observed across ten views should reconstruct as a single thin surface. In practice, small errors in camera pose and depth can split the multi-view point cloud into separate offset layers, producing the layered wall artifacts in \cref{fig:exp:wall}.
Reducing such discrepancies depends on accurate sub-patch localization of edges and surfaces during cross-view reasoning.

Current feed-forward architectures represent each $16{\times}16$ or $14{\times}14$ image patch as a single token so that multi-view attention remains tractable.
High-dimensional patch tokens can encode rich local appearance implicitly through large-scale training, but cross-view attention still interacts only through a single vector per patch, compressing sub-patch detail and layout before views interact.
Dense prediction heads, in turn, recover pixel-level geometry mainly from these coarse token states.
Raising input resolution or adding high-resolution branches, as in CARVE, DAGE, and HD-VGGT~\cite{xu2026carve,ngo2026dage,chen2026hdvggt}, alleviates this bottleneck at the cost of longer token sequences, auxiliary encoders, or post-hoc refinement stages.
We instead ask a complementary question: \emph{can pixel-level detail already present at the input resolution, together with its sub-patch position, participate directly in multi-view attention without increasing the global token count?}

To study this question, we analyze in \cref{sec:analysis} how pretrained \vggto uses sub-patch detail.
Bicubically upsampling input images substantially lowers depth error near geometric boundaries even though interpolation adds no new scene detail, indicating that pixel-level cues already present in the input are underused by patch-level computation.
At the same time, 2D correspondences read out from intermediate layers are far less accurate than those implied by the final geometry, and injecting refined matches at a single intermediate stage brings inconsistent gains, with depth accuracy deteriorating on 68.5\% of validation pairs even when ground-truth supervision reduces the 2D matching error by 33.8\%.
These findings suggest that geometric accuracy benefits more from integrating sub-patch detail throughout multi-view attention than from extracting or injecting explicit matches once.

Based on this insight, we propose \textbf{\ours}, a Pixel-Aware Visual Geometry Transformer that brings sub-patch pixel detail, paired with its local position, into cross-view attention.
In standard multi-view attention, all heads of a patch token read the same patch-level vector.
As shown in \cref{fig:method}, \ours instead repurposes the existing attention heads as spatially anchored sub-patch channels. Rather than adding pixel tokens to global attention, we partition the pixel features of each patch into sub-patch \emph{cells} indexed by sub-patch position and pair each cell with one head.
Each cell modulates the queries, keys, and values of its paired head to steer cross-view selection and aggregation, while the head's output writes back to update the cell for subsequent layers.
Through this \emph{bidirectional pixel--context exchange}, sub-patch features both guide and accumulate multi-view context across layers at an unchanged global token count.

We instantiate \ours on \vggto by coupling a context-aware pixel stream with its image encoder, pairing sub-patch cells with the attention heads of its multi-view aggregator, and feeding both to the dense geometry head alongside an auxiliary local matching loss.
Zero-initialized residuals preserve the pretrained model at initialization and keep the global token sequence and output interfaces unchanged.

We evaluate \ours on the six-dataset \vggto suite, the DA3 benchmark, and a boundary benchmark against both the official \vggto{} checkpoint and a matched fine-tuned baseline, \ftbase, and further transfer the design to DA3-Giant.
As shown in \cref{fig:teaser} and \cref{tab:suite}, \ours achieves state-of-the-art overall pose and depth accuracy on the six-dataset \vggto suite and improves every dataset over \vggto{} while adding only 0.8\% parameters.
Controlled ablations verify the contributions of pixel content, spatial pairing, and bidirectional exchange.

Our main contributions are summarized as follows:
\begin{itemize}
    \item We propose \ours, a feed-forward 3D reconstruction architecture that maintains context-aware pixel features alongside patch tokens at the original input resolution and feeds them \mbox{to the dense geometry head.}
    \item We repurpose the existing attention heads as spatially anchored sub-patch channels via head-aligned Q/K/V modulation and attention-output write-back, without increasing the global token count.
    \item We demonstrate consistent pose and depth gains on all six datasets of the \vggto suite over both official and matched fine-tuned baselines, effective transfer to DA3-Giant, and controlled analyses of pixel content, spatial pairing, and bidirectional updates.
\end{itemize}

\section{Related Work}
\label{sec:related}

\paragraph{Feed-forward 3D reconstruction.}
Classical pipelines recover cameras with structure-from-motion and dense geometry with multi-view stereo~\cite{hartley2004mvg,schoenberger2016colmap,yao2018mvsnet,wang2021patchmatchnet}, and learned variants make camera estimation differentiable~\cite{wang2023posediffusion,wang2024vggsfm,li2025megasam}.
DUSt3R~\cite{wang2024dust3r} and MASt3R~\cite{leroy2024mast3r} instead regress dense pointmaps directly from image pairs, and follow-up work extends this formulation to dynamic scenes~\cite{zhang2025monst3r}, many views~\cite{yang2025fast3r}, streaming inputs~\cite{wang2024spann3r,wang2025cut3r}, and sparse uncalibrated views~\cite{zhang2025flare}.
VGGT~\cite{wang2025vggt} alternates within-frame and cross-view self-attention to predict cameras and dense geometry across multiple views, and follow-up models introduce permutation equivariance, metric scale, and ray--depth outputs~\cite{wang2025pi3,keetha2025mapanything,lin2025da3}, and extend the paradigm to panoramic imagery~\cite{guo2026panovggt} and causal 4D reconstruction from monocular video~\cite{miao2026causal}.
Related feed-forward models predict 3D Gaussians for novel view synthesis~\cite{charatan2024pixelsplat,chen2024mvsplat,miao2026hiqgs} or depth and point maps from a single image~\cite{yang2024dav2,wang2025moge,sun2025depthac}, and 3D Gaussians also support text-to-3D scene generation~\cite{li2024dreamscene}.
We build on \vggto~\cite{wang2026vggtomega}, which pairs a DINOv3 encoder~\cite{simeoni2025dinov3} with an alternating-attention aggregator, preserving its patch-token sequence and output interfaces.

\paragraph{High-resolution feature integration.}
CARVE~\cite{xu2026carve} merges features from a high-resolution stream into coarse patch tokens via per-frame cross-attention before the main transformer, as compared in \cref{sec:s:arch}.
DAGE~\cite{ngo2026dage} routes coarse global context through an adapter to a high-resolution per-frame stream before dense prediction, while HD-VGGT~\cite{chen2026hdvggt} refines coarse geometry with high-resolution image guidance.
Rather than adding a higher-resolution input stream, \ours operates on the same input image as the baseline, uses sub-patch cells to condition per-head Q/K/V inside late cross-view global attention, and updates those cells with the outputs of their paired heads.

\paragraph{Head-conditioned sub-patch tokens.}
TNT~\cite{han2021tnt} couples inner and outer patch tokens in a single ViT, and DuSPiT~\cite{bai2026duspit} couples patch and pixel features for image generation.
Unlike these methods, \ours extends bidirectional fine--coarse coupling into cross-view aggregation, where sub-patch cells continue to evolve across layers.
PE-Field~\cite{bai2026pefield} and Pose-ICL~\cite{han2026poseicl} associate sub-patch positions with attention heads for image generation, while PAGE-4D~\cite{zhou2026page4d} weights attention with dynamic-region masks.
In contrast, \ours couples sub-patch positional structure with explicit pixel features, pairing each head with a sub-patch cell so that fine features condition cross-view attention and retain the resulting updates across layers, with zero-initialized residuals~\cite{zhang2023controlnet,hu2022lora} preserving the pretrained model at initialization.

\paragraph{Dense correspondence for 3D reconstruction.}
Learned matchers estimate explicit 2D correspondences, from sparse keypoint matching~\cite{sarlin2020superglue} and dense optical flow~\cite{teed2020raft} to dense matchers~\cite{edstedt2023dkm,edstedt2024roma,edstedt2025romav2} and detector-free matchers~\cite{sun2021loftr,wang2024efficientloftr} that refine coarse matches with finer-resolution features.
DINO-VO~\cite{azhari2025dinovo} uses DINOv2~\cite{oquab2024dinov2} features for sparse matching in visual odometry, while Selfi~\cite{deng2026selfi} aligns VGGT features through a reprojection-based consistency loss.
Flow3r~\cite{cong2026flow3r} instead supervises visual geometry models with dense 2D flow, and recent analyses probe how VGGT-style models encode correspondence~\cite{nordstrom2026romaomega}, epipolar geometry~\cite{bratulic2025geometric}, co-visibility~\cite{ziliotto2026overlap}, and layer-wise roles~\cite{zhang2026layers,sun2026avggt}.
Adapting coarse-to-fine refinement to feed matched features into \vggto does not consistently improve reconstruction, as analyzed in \cref{sec:feedback}.
\ours instead supplies pixel features and their sub-patch positions directly to the attention heads, which learn how to aggregate this evidence and return cross-view updates throughout the selected layers.

\section{Motivation}
\label{sec:analysis}

To understand what limits sub-patch geometric precision when cross-view attention operates on patch tokens, we run two diagnostic experiments on the official pretrained \vggto{} checkpoint~\cite{wang2026vggtomega}.
The first tests whether depth errors near geometric boundaries stem from insufficient detail in the input image or from underuse of pixel-level cues already present in it.
The second examines whether intermediate correspondences are reliable and whether refining them with fine-grained local features in a coarse-to-fine step and feeding the matched features back suffices to improve 3D reconstruction.
Experiments are conducted on image pairs with ground-truth depth and cameras from \mvs~\cite{huang2018deepmvs}, \blended~\cite{yao2020blendedmvs}, and \tartan~\cite{wang2020tartanair}.
Following \vggto, the resolution settings 224, 416, and 512 denote aspect-preserving input-size budgets rather than fixed image widths.
Further experimental details are provided in \cref{sec:s:analysis}.

\subsection{Resolution versus information}
\label{sec:underuse}

Increasing input resolution is a straightforward way to improve geometric precision, but it simultaneously changes two factors: the image information available to the model and the spatial granularity of its patch-based computation.
To better understand these effects, we compare reconstruction results obtained from the original low-resolution inputs and their bicubically upsampled counterparts.
Since interpolation introduces no new scene observations, any improvements from upsampling cannot be attributed to newly captured visual details in the input images.

\begin{wrapfigure}[21]{R}{.44\textwidth}
\centering
\includegraphics[trim=0bp 3bp 0bp 4bp,clip,width=\linewidth]{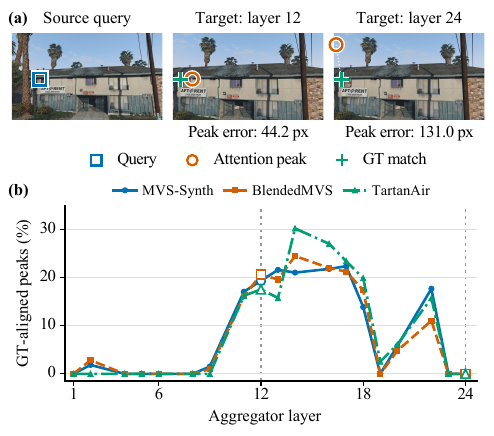}
\caption{\textbf{Cross-view attention localizes matches best in intermediate layers.}
Mean attention over all 16 heads on frozen \vggto{}.
\textbf{(a)} Target-frame attention for a source query at layers 12 and 24.
\textbf{(b)} Peaks within 1\% of the image diagonal from~ground~truth.}
\label{fig:attention_diagnostic}
\end{wrapfigure}

Empirically, bicubically upsampling a 224-budget input to 512 ($224{\to}512$) reduces boundary depth error (AbsRel) by 36.2\% on \mvs, 27.6\% on \blended, and 23.4\% on \tartan.
We further examine two potential alternative explanations for these consistent boundary improvements.

\textbf{(1) Are the gains merely due to the evaluation resolution?}
To examine this possibility, we re-evaluate both predictions on the same 224-budget GT grid.
The error reductions remain substantial at 34.8\%, 33.1\%, and 21.6\%, respectively, indicating that the improvements are not simply artifacts of \mbox{the evaluation resolution.}

\textbf{(2) Are the gains primarily caused by a mismatch between the original input resolution and the model's training resolution?}
Since \vggto{} is pretrained with a 416 input budget, the improvement from $224{\to}512$ could partly reflect the poor performance of the model at the substantially lower 224 budget.
To examine this possibility, we instead start from the native 416-budget input.
Bicubic upsampling from 416 to 512 still reduces boundary error by 9.0\% on \mvs and 13.2\% on \blended, and native 512 inputs show no statistically significant advantage over $416{\to}512$ on any dataset.
This suggests that the benefits of upsampling cannot be explained solely by the resolution mismatch between the original low-resolution input and the training budget.

Together, these comparisons suggest that the benefits of higher input resolution cannot be attributed solely to additional visual information.
At a fixed patch size, bicubic upsampling increases the number of patch tokens and substantially improves depth accuracy near boundaries, even without introducing new scene observations.
However, the increased token count also raises the computational cost of global attention.
This motivates a complementary question: \emph{how can fine-grained visual evidence already present at the original input resolution participate more directly in multi-view reasoning without increasing the global token count?}

\subsection{Correspondence versus reconstruction quality}
\label{sec:gap}

A natural approach to incorporating fine-grained visual evidence into multi-view reasoning is coarse-to-fine correspondence refinement.
Dedicated 2D matchers, such as LoFTR, EfficientLoFTR, and RoMa, first establish coarse correspondences and then refine them using higher-resolution local features~\cite{sun2021loftr,wang2024efficientloftr,edstedt2024roma}.
We investigate whether this strategy can similarly improve feed-forward 3D reconstruction by refining intermediate correspondences and feeding the matched features back into the reconstruction network.

\begin{figure}[!t]
\vspace{-3pt}
\centering
\includegraphics[width=\linewidth]{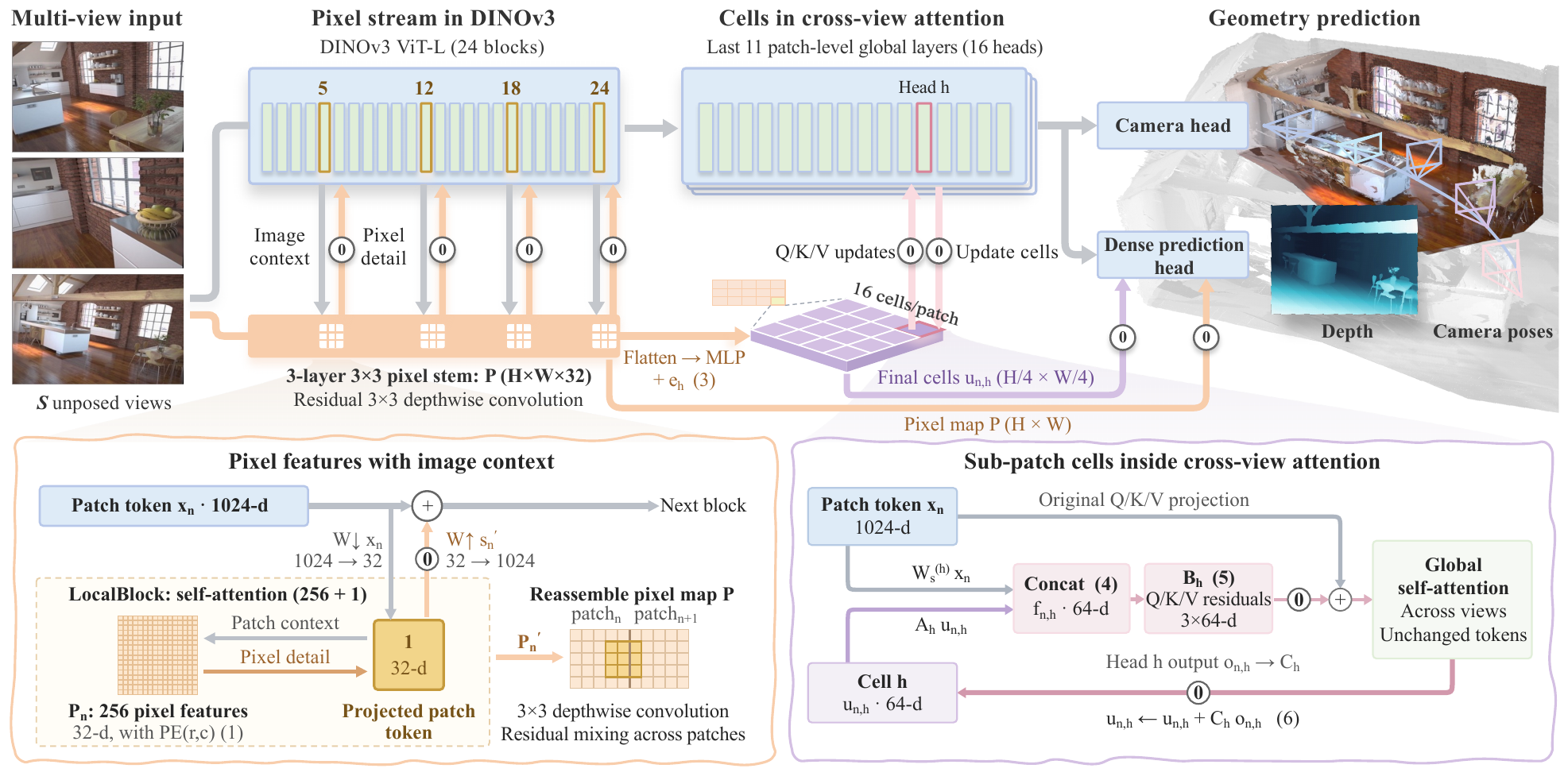}\vspace{-3pt}
\caption{\textbf{Overview of \ours.}
\emph{Top:} a full-resolution \emph{pixel stream} (orange) exchanges local detail and image context with DINOv3 patch tokens, forms a $4{\times}4$ grid of sub-patch \emph{cells} per patch (purple), and interacts bidirectionally with the $M{=}16$ attention heads across the late cross-view global layers before dense decoding.
\emph{Bottom left:} within-patch token--pixel self-attention followed by cross-patch depthwise convolution.
\emph{Bottom right:} head-aligned Q/K/V modulation and attention-output write-back, where circles marked \texttt{0} denote zero-initialized projections.}
\label{fig:method}
\vspace{-5pt}
\end{figure}

To explore this possibility, we first examine whether \vggto's intermediate aggregator layers provide reliable coarse correspondence cues for subsequent refinement.
We extract correspondences using token similarity and attention-based readouts, and find that they are substantially less accurate than those derived from the model's final depth and camera predictions.
Interestingly, as shown in \cref{fig:attention_diagnostic}, a layer-wise analysis reveals that attention peaks align most closely with ground-truth correspondences in intermediate layers and become less accurate in the final layers.
However, this decline in correspondence alignment does not imply that later layers are less important for geometric prediction, as removing the final aggregator group increases mean camera rotation error from 5.78\dg{} to 10.11\dg{}.
These observations suggest that the explicit correspondence information read from attention does not necessarily reflect the actual contribution of each layer to the final geometric predictions.

\label{sec:feedback}
We further investigate whether explicitly refining intermediate matches can improve reconstruction.
Following coarse-to-fine matching, we introduce local correspondence refinement after aggregator group~12, using coarse attention to identify candidate regions and fine-grained features from a separate branch to refine correspondences.
The matched features are subsequently fed back into the patch representations.
We explore two variants: discrete local window search (\fbhard)~\cite{sun2021loftr,wang2024efficientloftr} and differentiable Gauss--Newton refinement (\fbsoft)~\cite{lindenberger2021pixsfm,edstedt2024roma}.
Neither variant consistently improves the final reconstruction.
One possible limitation is that inaccurate coarse attention may direct local refinement away from the correct matching regions.
However, improving the intermediate matching accuracy alone does not resolve this issue.
When we fine-tune the intermediate matcher using ground-truth correspondences, its 2D matching error decreases by 33.8\% relative to an otherwise identical control run, whereas depth accuracy deteriorates on 68.5\% of the evaluated validation pairs.

These results highlight a distinction between \emph{intermediate correspondence accuracy} and \emph{final geometric accuracy}.
Unlike dedicated 2D matchers, feed-forward reconstruction models jointly estimate camera poses and dense geometry, and their intermediate representations need not correspond directly to explicit pixel matches.
Consequently, improving correspondences at an intermediate layer does not necessarily benefit the subsequent geometric reasoning process.

\paragraph{Design insight.}
\label{sec:design}
Together, both analyses suggest integrating native-resolution sub-patch features directly into cross-view attention at the original token count, rather than upsampling the input or injecting explicit intermediate matches.
Because geometric reasoning unfolds across layers, these features should both condition cross-view aggregation and absorb its updates iteratively---the principle behind the bidirectional pixel--context exchange of \ours{} in \cref{sec:method}.

\section{Method: \ours}
\label{sec:method}

\paragraph{Overview.}
We build on \vggto-1B~\cite{wang2026vggtomega}, which follows the architecture of VGGT~\cite{wang2025vggt}.
Its 24-block DINOv3 ViT-L encoder~\cite{simeoni2025dinov3} represents each $16{\times}16$ image patch~$n$ by a token $x_n\in\mathbb{R}^{1024}$.
Its 24-group aggregator alternates between within-image and cross-view global self-attention, where each global layer has $M{=}16$ attention heads of dimension 64.
Finally, a camera head estimates camera parameters and a DPT head~\cite{ranftl2021dpt} predicts per-pixel depth and confidence, placing every pixel in a shared 3D coordinate frame.

Although each $x_n$ has high channel capacity, representing a $16{\times}16$ patch by a single vector compresses sub-patch detail and spatial layout during cross-view attention, while the DPT head recovers pixel-level geometry mainly from coarse token states.
As illustrated in \cref{fig:method}, \ours preserves this pipeline, input resolution, and global token sequence while introducing \emph{bidirectional pixel--context exchange} across the network.
Inside the encoder, a full-resolution \emph{pixel stream} exchanges local detail and image-level context with the DINO patch tokens, as detailed in \cref{sec:stream}.
Inside the aggregator, the context-aware pixel features are partitioned into sub-patch \emph{cells}, each paired with one attention head.
Each cell conditions its paired head's cross-view attention and incorporates the head's output into its state across successive layers, as described in \cref{sec:cells}.
Both the updated sub-patch cells and the full-resolution pixel map then feed into the dense geometry head alongside the patch tokens, as explained in \cref{sec:training}.
We present the core formulation below, while LayerNorm placement and exact layer specifications are provided in \cref{sec:s:arch}.

\subsection{Pixel features with image context}
\label{sec:stream}

Given an image $I\in\mathbb{R}^{H\times W\times 3}$, a lightweight convolutional stem ($\mathrm{Stem}$), consisting of three $3{\times}3$ stride-1 convolutions with output channel dimensions of 16, 32, and 32, extracts a full-resolution \emph{pixel feature map} $P\in\mathbb{R}^{H\times W\times 32}$.
Raw stem features capture sharp edges and textures at full resolution but have only a small local receptive field, whereas each patch token $x_n$ gathers image-wide semantic context through DINOv3 attention at the expense of sub-patch spatial layout.
Coupling the two streams allows pixel features to acquire global image context before multi-view interaction while returning position-aware local detail to $x_n$.
Specifically, within each patch~$n$, the pixel at local coordinates $(r,c)\in\{0,\dots,15\}^2$ is augmented with a shared 2D sinusoidal positional encoding $\mathrm{PE}(r,c)\in\mathbb{R}^{32}$~\cite{vaswani2017attention}:
\begin{equation}
P_n(r,c) = \mathrm{Stem}(I)_n(r,c) + \mathrm{PE}(r,c).
\label{eq:pos}
\end{equation}
While $x_n$ encodes the coarse patch location within the image, $\mathrm{PE}(r,c)$ explicitly specifies the sub-patch pixel coordinates.

Let $P_n\in\mathbb{R}^{256\times 32}$ denote the 256 pixel features of patch~$n$.
After encoder blocks 5, 12, 18, and 24, we project $x_n$ to 32 dimensions via $W_{\downarrow}\colon\mathbb{R}^{1024}\to\mathbb{R}^{32}$ and apply a lightweight two-head transformer block ($\mathrm{LocalBlock}$) jointly over the projected token and its 256 pixel features, as shown in the bottom-left panel of \cref{fig:method}:
\begin{equation}
s_n',\, P_n' = \mathrm{LocalBlock}(W_{\downarrow}x_n,\, P_n),
\quad x_n \leftarrow x_n + W_{\uparrow}s_n'.
\label{eq:local}
\end{equation}
Within this local block, all 257 elements attend to one another, allowing pixels to absorb image-level context from the patch token while the updated summary $s_n'\in\mathbb{R}^{32}$ returns fine detail to $x_n$ through a zero-initialized projection $W_{\uparrow}\colon\mathbb{R}^{32}\to\mathbb{R}^{1024}$.
Because the pixel features carry $\mathrm{PE}(r,c)$, this summary preserves the spatial arrangement of details within the patch rather than being permutation-invariant to pixel order.
After each exchange, we reassemble the updated $\{P_n'\}$ into the full-resolution map $P$ and apply a residual $3{\times}3$ depthwise convolution so that neighboring pixels communicate across patch boundaries.

\subsection{Sub-patch cells inside cross-view attention}
\label{sec:cells}

After the encoder, the pixel features carry both local detail and image-level context, whereas cross-view global attention still operates on patch tokens alone, and appending pixel tokens would multiply the sequence length.
In standard multi-head attention, all $M$ heads of token $x_n$ project the same patch-level vector, diversifying across feature subspaces without explicit sub-patch specialization.
We instead repurpose the existing $M$ heads as spatially anchored sub-patch channels by partitioning the pixel features within each patch into $M$ sub-patch \emph{cells}, paired with their sub-patch positions, and binding each cell to a dedicated head.
Because every head computes its own cross-view attention map and output, each sub-patch region gains a dedicated path to steer cross-view matching and accumulate multi-view updates without lengthening the global token sequence.

\paragraph{One sub-patch cell per head.}
In \vggto{} ($M{=}16$), we partition each $P_n$ into a $4{\times}4$ grid of non-overlapping cells $\{P_{n,h}\}_{h=1}^M$ indexed in raster order, so cell~$h$ covers a $4{\times}4$ pixel region and is paired with head~$h$ in every selected layer.
Each cell is flattened from $4{\times}4{\times}32$ to $\mathbb{R}^{512}$ and mapped to the head dimension by a two-layer MLP with hidden dimension 128 and output dimension 64, plus a learned cell-position embedding $e_h\in\mathbb{R}^{64}$:
\begin{equation}
u_{n,h} = \mathrm{MLP}(\mathrm{Flatten}(P_{n,h})) + e_h, \; h\in\{1,\dots,M\}.
\label{eq:pack}
\end{equation}
The resulting cell states $u_{n,h}\in\mathbb{R}^{64}$ are maintained alongside, rather than inside, the global token sequence.

\paragraph{Conditioning the attention.}
\label{sec:fold}
In each selected global layer, shown in the bottom-right panel of \cref{fig:method}, the original projections read the full token $x_n$ to produce head~$h$'s query, key, and value $q_{n,h},k_{n,h},v_{n,h}\in\mathbb{R}^{64}$.
We combine this patch context with the paired cell state to modulate them:
\begin{gather}
f_{n,h} = \mathrm{Concat}\big(W_s^{(h)}x_n,\; A_h u_{n,h}\big) \in \mathbb{R}^{64},\label{eq:fold}\\
(q,k,v)_{n,h} \leftarrow (q,k,v)_{n,h} + B_h f_{n,h}.\label{eq:qkv}
\end{gather}
Here a learned linear projection maps the complete $x_n$ to $\mathbb{R}^{512}$, which is split into 16 slices $W_s^{(h)}x_n\in\mathbb{R}^{32}$ so that every slice draws on the whole patch, while a head-specific projection $A_h\colon\mathbb{R}^{64}\to\mathbb{R}^{32}$ compresses $u_{n,h}$.
A zero-initialized linear layer $B_h\colon\mathbb{R}^{64}\to\mathbb{R}^{192}$ then produces three 64-dimensional residuals for the query, key, and value, which are added before the layer's existing query/key normalization.
Global self-attention then runs over the unchanged token sequence, in which camera and register tokens receive no residuals but attend to the cell-conditioned keys and values of the patch tokens.
Through the Q/K residuals, cell features adjust the attention weights, \ie, which patches in other views are attended to, whereas through the V residual, they enrich the content that is aggregated.

\paragraph{Updating cells across layers.}
Conditioning alone would treat fine-grained evidence as a static, one-way input.
To allow cells to also evolve through cross-view reasoning, we update each cell with the attention output $o_{n,h}\in\mathbb{R}^{64}$ of its paired head prior to the multi-head output projection:
\begin{equation}
u_{n,h} \leftarrow u_{n,h} + C_h\, o_{n,h},
\label{eq:writeback}
\end{equation}
where $C_h\colon\mathbb{R}^{64}\to\mathbb{R}^{64}$ is a zero-initialized linear projection.
The updated cell then conditions the same head in the next selected layer, so evidence gathered from other views is carried forward and refined rather than recomputed.
The full-resolution map $P$ preserves encoder features for final decoding, while $u_{n,h}$ accumulates cross-view updates.
We apply this exchange in the last 11 patch-level global layers, \ie, groups 12--14, 16--20, and 22--24, after coarse cross-view alignment is established, as shown in \cref{fig:attention_diagnostic}.
The intervening groups 15 and 21, along with three earlier groups in the 24-group aggregator, use the register attention of \vggto{}, which restricts inter-frame exchange to 16 learnable registers per frame~\cite{darcet2024registers,wang2026vggtomega}.
Because patch tokens in those register layers do not attend to other views directly, there is no cross-view patch attention for cells to condition, and we leave those groups unchanged.
Information also flows across cells through the multi-head output projection, which fuses all 16 heads back into $x_n$ to feed every head of the next layer, while each $u_{n,h}$ retains its own sub-patch update history.
The cell--head pairing stays fixed during fine-tuning, while the per-head projections $A_h$, $B_h$, and $C_h$ learn what to exchange.

\begin{table}[!t]
\caption{\textbf{Camera pose and depth on six static and dynamic datasets.} Zero-shot results on 67 scenes with 10 frames per scene. $^\dagger$Common input policy in \cref{sec:exp:protocol}; DAGE runs without refinement and DA3 poses use its ray head.}
\label{tab:suite}
\centering
\pvgtTableFont
\setlength{\tabcolsep}{1.175pt}
\begin{adjustbox}{max width=\linewidth}\begin{tabular}{@{}>{\raggedright\arraybackslash}p{125pt} *{6}{cc}@{}}
\toprule
\emph{Camera pose: AUC (\%)} & \multicolumn{6}{c}{Static scenes} & \multicolumn{6}{c}{Dynamic scenes}\\
\cmidrule(lr){2-7}\cmidrule(lr){8-13}
\multirow{2}{*}[-0.25ex]{Method} & \multicolumn{2}{c}{7 Scenes~\cite{shotton2013sevenscenes}} & \multicolumn{2}{c}{NRGBD~\cite{azinovic2022nrgbd}} & \multicolumn{2}{c}{ETH3D~\cite{schoeps2017eth3d}} & \multicolumn{2}{c}{DyCheck~\cite{gao2022dycheck}} & \multicolumn{2}{c}{Sintel~\cite{butler2012sintel}} & \multicolumn{2}{c}{TUM-Dyn.~\cite{sturm2012tum}}\\
\cmidrule(lr){2-3}\cmidrule(lr){4-5}\cmidrule(lr){6-7}\cmidrule(lr){8-9}\cmidrule(lr){10-11}\cmidrule(lr){12-13}
 & @3\dg$\uparrow$ & @30\dg$\uparrow$ & @3\dg$\uparrow$ & @30\dg$\uparrow$ & @3\dg$\uparrow$ & @30\dg$\uparrow$ & @3\dg$\uparrow$ & @30\dg$\uparrow$ & @3\dg$\uparrow$ & @30\dg$\uparrow$ & @3\dg$\uparrow$ & @30\dg$\uparrow$ \\
\midrule
MapAnything V1.1~\cite{keetha2025mapanything}$^\dagger$ & 14.1 & 78.7 & 35.9 & 87.2 & 20.4 & 60.9 & 2.5 & 60.1 & 4.4 & 41.7 & 5.8 & 45.5 \\
VGGT-1B~\cite{wang2025vggt}$^\dagger$ & 21.0 & 80.9 & 76.1 & 96.2 & 30.1 & 75.5 & 13.1 & 69.9 & 20.4 & 55.7 & 18.7 & 69.0 \\
$\pi^3$~\cite{wang2025pi3}$^\dagger$ & 23.2 & 83.2 & 76.0 & 96.9 & 36.8 & 79.2 & 26.2 & 78.9 & 20.4 & 54.2 & 18.8 & 65.3 \\
$\pi^4$~\cite{wang2026pi4}$^\dagger$ & 22.4 & 83.6 & 74.4 & 96.0 & 52.8 & 90.2 & 37.6 & 87.1 & 21.1 & 60.8 & 11.2 & 67.6 \\
DA3-Giant-1.1~\cite{lin2025da3}$^\dagger$ & 28.1 & \scnd{84.1} & \bestc{95.8} & \bestc{99.5} & \scnd{53.7} & 80.9 & \scnd{54.3} & \scnd{90.5} & 21.5 & 62.5 & 21.9 & \scnd{72.2} \\
DAGE~\cite{ngo2026dage}$^\dagger$ & 17.9 & 80.4 & 65.0 & 95.8 & 39.3 & 83.7 & 23.4 & 81.3 & 21.7 & 62.7 & \bestc{26.9} & 69.9 \\
\vggto-1B~\cite{wang2026vggtomega}$^\dagger$ & \scnd{31.6} & 83.9 & 89.5 & 98.7 & 53.3 & \scnd{90.9} & 48.1 & 89.7 & \scnd{32.8} & \scnd{69.8} & 23.4 & 72.1 \\
\vggto-FT & 31.5 & 83.8 & 87.9 & 98.4 & 49.2 & 89.6 & 42.8 & 88.5 & 31.4 & 66.5 & 22.3 & 70.8 \\
\midrule
\oursrow \ours (ours) & \bestc{34.0} & \bestc{84.4} & \scnd{92.9} & \scnd{99.2} & \bestc{64.1} & \bestc{93.9} & \bestc{55.1} & \bestc{91.7} & \bestc{37.5} & \bestc{70.7} & \scnd{25.5} & \bestc{76.1} \\
\midrule
\emph{Depth: $\delta_{1.25}$ (\%) and AbsRel} & $\delta_{1.25}\uparrow$ & AbsRel$\downarrow$ & $\delta_{1.25}\uparrow$ & AbsRel$\downarrow$ & $\delta_{1.25}\uparrow$ & AbsRel$\downarrow$ & $\delta_{1.25}\uparrow$ & AbsRel$\downarrow$ & $\delta_{1.25}\uparrow$ & AbsRel$\downarrow$ & $\delta_{1.25}\uparrow$ & AbsRel$\downarrow$ \\
\midrule
MapAnything V1.1~\cite{keetha2025mapanything}$^\dagger$ & \scnd{94.0} & 0.059 & 99.2 & 0.017 & 98.5 & 0.039 & 96.9 & 0.052 & 83.4 & 0.140 & 94.4 & 0.104 \\
VGGT-1B~\cite{wang2025vggt}$^\dagger$ & 92.8 & 0.061 & 99.3 & 0.011 & 98.7 & 0.024 & 92.2 & 0.070 & 83.5 & 0.143 & 93.2 & 0.090 \\
$\pi^3$~\cite{wang2025pi3}$^\dagger$ & 93.8 & 0.056 & 99.3 & \scnd{0.010} & \scnd{99.7} & 0.015 & 96.7 & 0.046 & 89.1 & 0.103 & \scnd{96.8} & \scnd{0.049} \\
$\pi^4$~\cite{wang2026pi4}$^\dagger$ & 93.9 & 0.055 & 99.3 & 0.012 & \bestc{99.8} & \scnd{0.014} & \scnd{97.7} & \scnd{0.035} & 89.2 & 0.110 & 96.5 & \bestc{0.048} \\
DA3-Giant-1.1~\cite{lin2025da3}$^\dagger$ & 93.9 & 0.056 & \scnd{99.4} & \bestc{0.009} & \scnd{99.7} & 0.016 & 96.7 & 0.050 & 87.8 & 0.109 & 94.9 & 0.086 \\
DAGE~\cite{ngo2026dage}$^\dagger$ & 93.9 & \scnd{0.054} & 99.3 & 0.012 & \bestc{99.8} & 0.015 & 97.1 & 0.040 & 89.0 & 0.105 & 96.4 & \scnd{0.049} \\
\vggto-1B~\cite{wang2026vggtomega}$^\dagger$ & 93.3 & 0.060 & 99.3 & 0.012 & \bestc{99.8} & \scnd{0.014} & 97.5 & 0.036 & \scnd{90.0} & \scnd{0.092} & 91.4 & 0.165 \\
\vggto-FT & 93.6 & 0.057 & 99.2 & 0.011 & \scnd{99.7} & 0.015 & 96.9 & 0.039 & 87.8 & 0.115 & 94.0 & 0.121 \\
\midrule
\oursrow \ours (ours) & \bestc{94.9} & \bestc{0.048} & \bestc{99.5} & \bestc{0.009} & \bestc{99.8} & \bestc{0.013} & \bestc{98.4} & \bestc{0.031} & \bestc{93.3} & \bestc{0.072} & \bestc{97.0} & \bestc{0.048} \\
\bottomrule
\end{tabular}\end{adjustbox}
\end{table}

\subsection{Geometry prediction and training}
\label{sec:training}

\paragraph{Geometry decoding.}
In \vggto{}, the DPT head reconstructs pixel-level depth and boundaries mainly from $1/16$-resolution patch tokens.
After our bidirectional exchange, \ours{} provides three complementary granularities: patch tokens at $1/16$ resolution aggregating scene-level context, updated cells $u_{n,h}$ at $1/4$ resolution retaining cross-view-aligned sub-patch states, and the full-resolution map $P$ preserving sharp image edges.
The camera head remains unchanged and reads the aggregator tokens directly, which already reflect cell-conditioned cross-view attention.
For dense prediction, we give the DPT head direct access to both fine-grained representations through two lightweight residual paths.
First, reassembling the $4{\times}4$ final cells $u_{n,h}\in\mathbb{R}^{64}$ per patch in spatial order yields an $H/4{\times}W/4{\times}64$ feature map, which is added to the DPT feature of the same resolution via a zero-initialized $1{\times}1$ convolution.
Second, a full-resolution path combines $P$ with upsampled DPT features to predict residual corrections to depth and confidence, and the two paths together add only 0.04M learnable parameters.

\paragraph{Initialization and cost.}
All residual output layers ($W_{\uparrow}$, $B_h$, $C_h$, and the decoder residual heads) are zero-initialized, so \ours{} exactly reproduces the pretrained \vggto{} behavior at the start of fine-tuning.
In total, \ours{} adds 9.52M parameters, or 0.8\% of the 1.14B baseline model, without introducing extra global tokens or global-attention calls.
Most of them, 9.07M, belong to the head-wise projections of the 11 modified global layers, whereas the pixel stem and the four local blocks account for only 0.32M.
As reported in \cref{sec:exp:cost}, inference latency on four $416{\times}416$ views rises by 25\% with almost no change in peak memory.

\paragraph{Training objective.}
We retain the reconstruction losses of \vggto{} and add a local window matching loss $\mathcal{L}_{\mathrm{aux}}$ weighted by 0.025, following the window-based fine matching formulation of~\cite{wang2024efficientloftr}.
Using ground-truth depth and cameras to project query pixels into target views, $\mathcal{L}_{\mathrm{aux}}$ supervises the softmax distribution of pixel-feature similarities over a $7{\times}7$ local window via KL divergence against a bilinear soft target, while random window shifts in $\{-2,\dots,2\}^2$ vary the target position so it does not always lie at the window center. Queries are kept only if their ground-truth correspondences pass depth, visibility, and cycle-consistency checks (\cref{sec:s:aux}).
This auxiliary loss supervises only the encoder's pixel map $P$ prior to cell construction and thus incurs no additional inference overhead.

\section{Experiments}
\label{sec:experiments}

\subsection{Experimental setup}
\label{sec:exp:setup}

\paragraph{Training and matched baseline.}
We initialize \ours{} from the official \vggto{} checkpoint~\cite{wang2026vggtomega}, which the \vggto{} authors report was retrained after removing overlap with the evaluation benchmarks and recommend for benchmark comparisons.
We train \ours{} for 80 epochs on 49 RGB-D datasets that exclude all evaluation scenes, as listed in \cref{tab:s:data}.
All evaluations on the \vggto{} suite and the DA3 benchmark are zero-shot.
On the boundary benchmark, DynamicReplica and Hypersim contribute training splits, so we evaluate them on held-out scenes.
To separate the effect of the architecture from that of additional training, we also fine-tune \vggto{} on the same data with the same schedule and denote it \ftbase{}.
The ablations in \cref{tab:ablation} use a shorter 40-epoch schedule for both models under otherwise identical settings.

\begin{table}[!t]
\caption{\textbf{Pose and reconstruction on the DA3 benchmark~\cite{lin2025da3}.} Zero-shot RGB-only results with up to 100 views per scene on the official DA3 splits; F1 in \% and chamfer distance (CD) in mm. $^\dagger$Common input policy in \cref{sec:exp:protocol}.}
\label{tab:da3}
\centering
\pvgtTableFont
\setlength{\tabcolsep}{1.55pt}
\begin{adjustbox}{max width=\linewidth}\begin{tabular}{@{}>{\raggedright\arraybackslash}p{110pt} *{5}{ccc}@{}}
\toprule
\multirow{2}{*}[-0.25ex]{Method} & \multicolumn{3}{c}{HiRoom~\cite{lin2025da3}} & \multicolumn{3}{c}{ETH3D~\cite{schoeps2017eth3d}} & \multicolumn{3}{c}{DTU~\cite{aanaes2016dtu}} & \multicolumn{3}{c}{7 Scenes~\cite{shotton2013sevenscenes}} & \multicolumn{3}{c}{ScanNet++~\cite{yeshwanth2023scannetpp}}\\
\cmidrule(lr){2-4}\cmidrule(lr){5-7}\cmidrule(lr){8-10}\cmidrule(lr){11-13}\cmidrule(lr){14-16}
 & @3\dg$\uparrow$ & @30\dg$\uparrow$ & F1$\uparrow$ & @3\dg$\uparrow$ & @30\dg$\uparrow$ & F1$\uparrow$ & @3\dg$\uparrow$ & @30\dg$\uparrow$ & CD$\downarrow$ & @3\dg$\uparrow$ & @30\dg$\uparrow$ & F1$\uparrow$ & @3\dg$\uparrow$ & @30\dg$\uparrow$ & F1$\uparrow$ \\
\midrule
$\pi^3$~\cite{wang2025pi3}$^\dagger$ & 66.8 & 94.8 & 75.7 & 32.8 & 85.8 & 68.4 & 63.1 & 94.9 & 3.10 & 25.6 & 86.0 & 41.4 & 52.0 & 93.1 & 60.9 \\
VGGT-1B~\cite{wang2025vggt}$^\dagger$ & 48.1 & 88.1 & 55.5 & 29.3 & 81.7 & 62.7 & 79.6 & 85.3 & 1.96 & 23.1 & 84.7 & 47.7 & 59.6 & 94.4 & 67.7 \\
DA3-Giant-1.1~\cite{lin2025da3}$^\dagger$ & \scnd{81.1} & \scnd{96.4} & \scnd{86.8} & \scnd{46.1} & 90.7 & \bestc{77.4} & \scnd{94.2} & \scnd{99.4} & \scnd{1.75} & \scnd{27.2} & \bestc{86.7} & \scnd{51.1} & \bestc{83.2} & \bestc{98.1} & \bestc{77.7} \\
\midrule
\vggto-1B~\cite{wang2026vggtomega}$^\dagger$ & 76.4 & 94.8 & 78.3 & 42.5 & \scnd{91.7} & \scnd{76.5} & 93.9 & \scnd{99.4} & 2.29 & \bestc{27.8} & 86.4 & 50.0 & 80.1 & 97.7 & 68.2 \\
\vggto-FT & 74.3 & 94.8 & 81.9 & 37.2 & 90.5 & 76.1 & 92.3 & 99.2 & 1.94 & \scnd{27.2} & 86.4 & 50.6 & 76.9 & 97.4 & 67.9 \\
\oursrow \ours (ours) & \bestc{91.3} & \bestc{98.9} & \bestc{91.7} & \bestc{51.3} & \bestc{93.3} & 74.5 & \bestc{95.9} & \bestc{99.6} & \bestc{1.64} & 26.9 & \scnd{86.5} & \bestc{51.3} & \scnd{80.9} & \scnd{97.9} & \scnd{74.1} \\
\bottomrule
\end{tabular}\end{adjustbox}
\end{table}

\begin{figure}[!t]
\centering
\makebox[\linewidth][l]{\hspace*{-3pt}\includegraphics[width=1.0\linewidth]{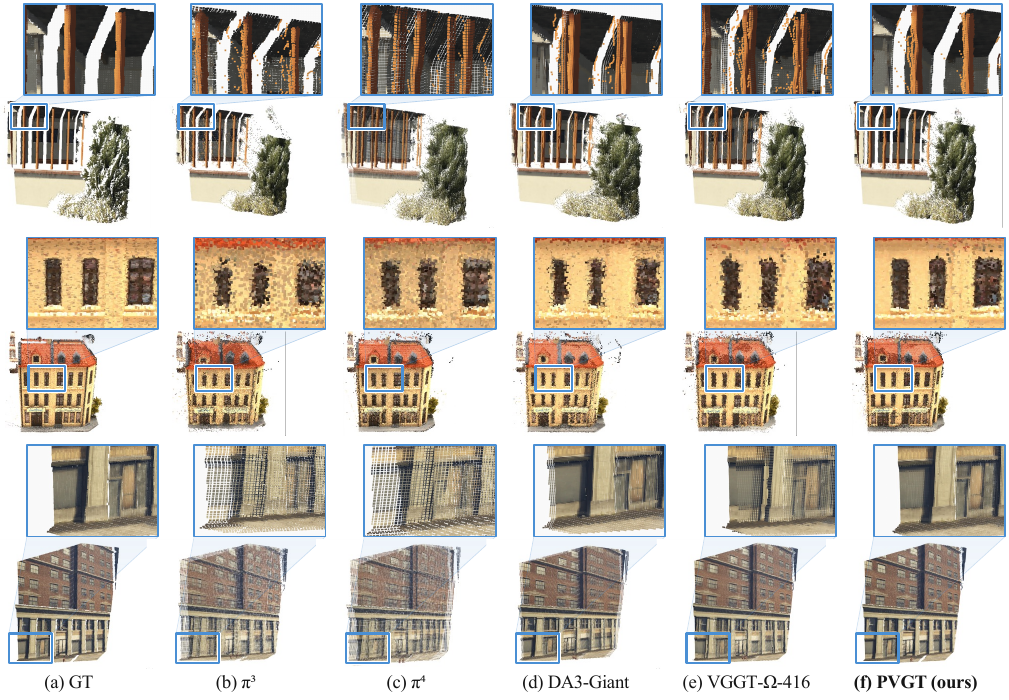}}
\caption{\textbf{Qualitative point cloud comparisons.}
From top to bottom, predictions from 2, 10, and 2 unposed views are $\mathrm{Sim}(3)$-aligned to the ground truth and rendered from a shared viewpoint across (a)--(f), with blue insets highlighting thin structures and facade geometry.}
\label{fig:exp:clouds}
\end{figure}

\paragraph{Benchmarks and evaluation protocol.}
\label{sec:exp:protocol}
We evaluate on the six-dataset \vggto{} suite~\cite{wang2026vggtomega}, the DA3 benchmark~\cite{lin2025da3}, and a boundary benchmark of 109 sequences from Sintel~\cite{butler2012sintel}, ETH3D~\cite{schoeps2017eth3d}, DynamicReplica~\cite{karaev2023dynamicstereo}, and Hypersim~\cite{roberts2021hypersim}.
On the first two, all models share an aspect-preserving input policy whose longest side is 512 for patch size 16 and 518 for patch size 14, which roughly matches the 416 budget used to train \vggto{} and \ours{}.
The boundary benchmark uses the native 416 budget.
On the \vggto{} suite and the boundary benchmark, every method sees the same ten frames per scene, sampled with a fixed seed.
Depth predictions are median-scaled to the ground truth, clipped to $[0.1,100]$\,m, and then evaluated after per-frame scale and shift alignment.
We report pose AUC together with depth AbsRel and $\delta_{1.25}$, and give the full protocol in \cref{sec:s:protocol}.
In all tables, bold and underlined entries mark the best and second-best results within each comparison group, and tied entries share the same mark.

\begin{figure}[!t]
\centering
\includegraphics[width=\linewidth]{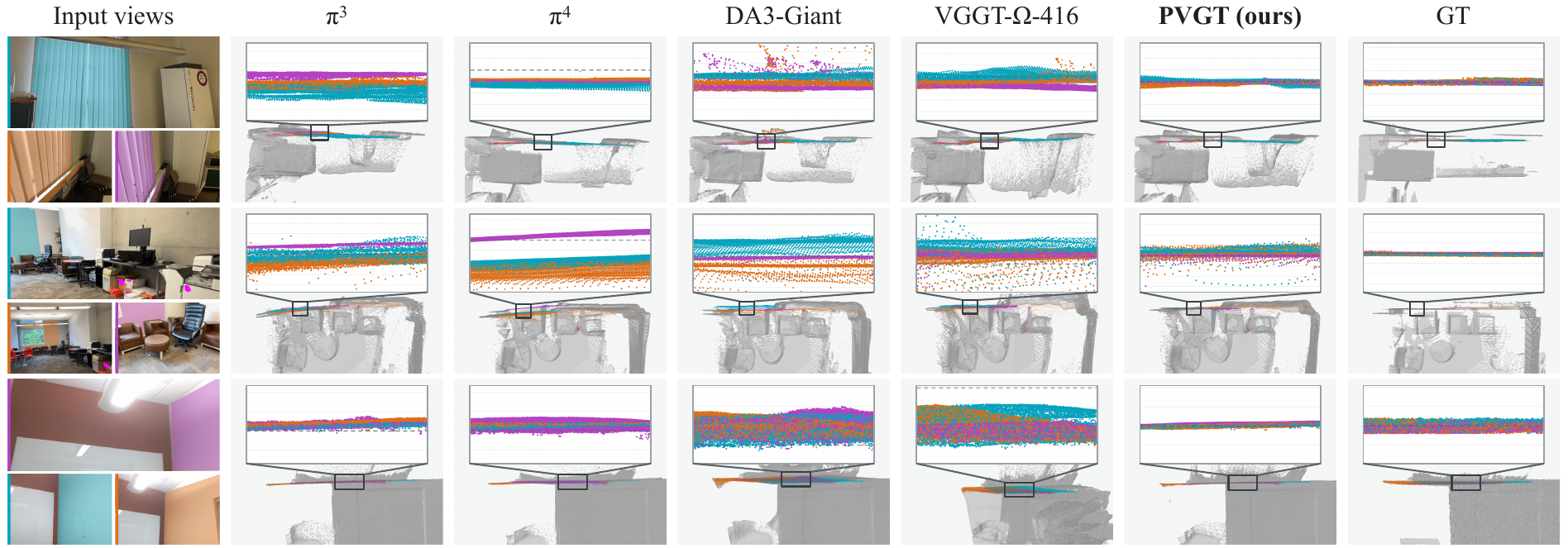}
\caption{\textbf{Cross-view wall alignment on 10-view sequences.}
Each panel shows the $\mathrm{Sim}(3)$-aligned point cloud (gray) viewed edge-on along one wall, with the reconstructed wall from three views colored to match the tinted walls on the left.
The inset enlarges the boxed 0.4\,m-wide region, where the dashed line marks the ground-truth wall and grid lines are 5\,cm apart under a shared vertical scale per row.
A thin band of overlapping colors on the dashed line indicates consistent multi-view alignment, whereas separated layers indicate misalignment.}
\label{fig:exp:wall}
\end{figure}

\begin{figure}[!t]
\centering
\includegraphics[width=\linewidth]{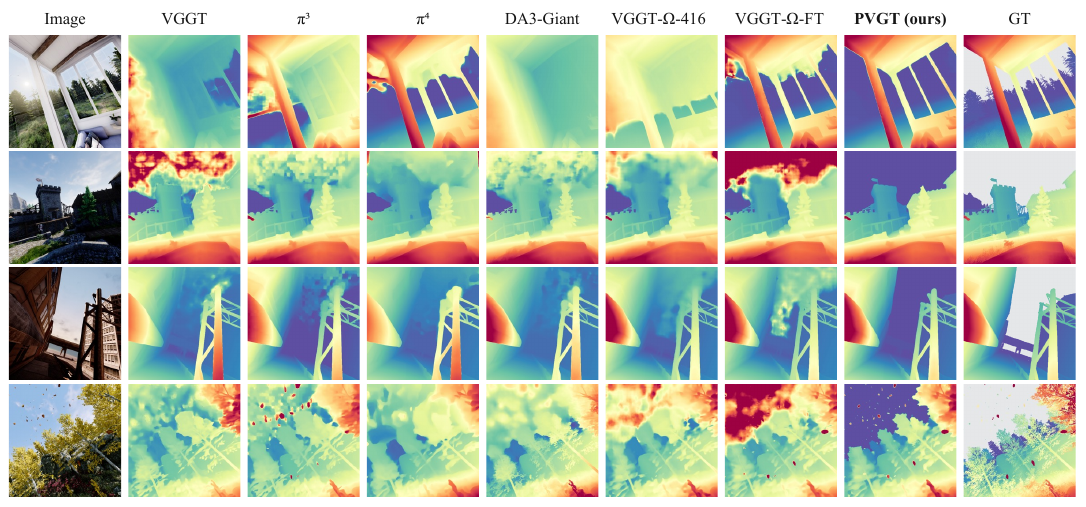}
\caption{\textbf{Qualitative depth comparisons.} Predictions are aligned per frame to the ground truth in inverse depth and visualized under a shared 2nd--98th GT percentile range (light gray: invalid GT depth).}
\label{fig:exp:depth}
\end{figure}

\subsection{Main benchmark comparisons}
\label{sec:exp:main}

\paragraph{\vggto{} benchmark suite.}
As shown in \cref{tab:suite}, \ours{} achieves the best overall pose and depth accuracy among all compared methods, ranking first or tied for first on all 12 depth metrics and on 9 of the 12 pose metrics.
Compared with its base model \vggto{}, it improves pose accuracy and lowers depth error on every dataset, raising mean AUC@3\dg{} from 46.5 to 51.5 with the largest gain of 10.8 points on ETH3D and reducing mean AbsRel from 0.063 to 0.037.
The gain is larger at the strict 3\dg{} threshold than at 30\dg{}, which points to finer cross-view alignment rather than broader scene generalization.
Plain fine-tuning on our data lowers the pose accuracy of \vggto{}, so the pose margin of \ours{} over \ftbase{} grows to 7.3 points in mean AUC@3\dg{}.
The depth improvement also holds when the outlier result of \vggto{} on TUM-Dyn.\ is excluded.
\ours{} further matches or outperforms DAGE~\cite{ngo2026dage}, which adds a high-resolution per-frame stream, on every metric except for pose at 3\dg{} on TUM-Dyn., where DAGE is slightly better.

\paragraph{Other benchmarks.}
On the DA3 benchmark in \cref{tab:da3}, which uses up to 100 views per scene, \ours{} improves pose AUC@3\dg{} over \vggto{} on four of the five datasets, for example from 76.4 to 91.3 AUC@3\dg{} on HiRoom, and is slightly lower on 7 Scenes.
Its point clouds are also more accurate on most datasets, with the lowest chamfer distance on DTU among all methods, although its F1 score on ETH3D is lower than that of \vggto{}.

\subsection{Qualitative comparisons}
\label{sec:exp:qual}

\cref{fig:exp:clouds,fig:exp:wall} compare point clouds under shared cameras after sequence-level $\mathrm{Sim}(3)$ alignment~\cite{umeyama1991}.
In \cref{fig:exp:clouds}, $\pi^3$~\cite{wang2025pi3} and $\pi^4$~\cite{wang2026pi4} leave striping artifacts on building facades and \vggto{} produces cracks along thin pillars, whereas \ours{} recovers window frames, pillars, and facade edges much closer to the ground truth.
In \cref{fig:exp:wall}, the baselines place the same flat wall at slightly different offsets across views, which splits it into separate layers, whereas \ours{} aligns the three highlighted views into a single thin surface.
\cref{fig:exp:depth} further compares the per-frame depth predictions of representative methods against the ground truth.

\FloatBarrier

\subsection{Dissecting the source of gains}
\label{sec:exp:detail}

\paragraph{Boundary versus interior depth.}
\cref{tab:edge} separates depth error near geometric boundaries from the rest of the image.
Compared with the matched \ftbase{}, \ours{} lowers both boundary and interior error on all five splits, and its mean boundary error is 12.2\% lower when ETH3D, which has almost no boundary pixels, is excluded.
Plain fine-tuning already reduces interior error on three splits, so part of the interior gain over \vggto{} comes from additional training.
Against \vggto{} itself, \ours{} lowers boundary error on four splits, is on par on DR-test, and lowers interior error on all five splits, most notably on Sintel.

\begin{wraptable}[15]{R}{.53\textwidth}
\caption{\textbf{Boundary and interior depth.} 109 ten-frame sequences at the 416 input budget; see \cref{sec:exp:protocol}. First row: pixel share near depth edges. $^\dagger$9 of 13 ETH3D scenes contain boundary pixels.}
\label{tab:edge}
\centering\pvgtTableFont
\setlength{\tabcolsep}{1.7pt}
\begin{adjustbox}{max width=\linewidth,trim=0pt,clip}\begin{tabular}{@{}lccccc@{}}
\toprule
AbsRel (\%) $\downarrow$
& Sintel & ETH3D$^\dagger$ & DR-test & DR-val & Hypersim \\
\midrule
Boundary pixels (\%)
& 18.6 & 0.1 & 13.3 & 9.7 & 19.6 \\
\midrule
\multicolumn{6}{@{}l}{\emph{Near depth edges}}\\
\vggto-1B
& \scnd{14.84} & 15.22 & \bestc{4.97}
& 4.54 & 7.66 \\
\ftbase
& 16.41 & \scnd{14.57} & 5.18
& \scnd{4.49} & \scnd{7.29} \\
\oursrow \ours (ours)
& \bestc{12.92} & \bestc{7.79} & \scnd{5.00}
& \bestc{4.25} & \bestc{7.12} \\
\midrule
\multicolumn{6}{@{}l}{\emph{Elsewhere}}\\
\vggto-1B
& \scnd{7.01} & \scnd{0.83} & 0.99
& 1.11 & 2.01 \\
\ftbase
& 9.07 & 1.02 & \scnd{0.89}
& \scnd{0.88} & \scnd{1.46} \\
\oursrow \ours (ours)
& \bestc{4.43} & \bestc{0.73} & \bestc{0.77}
& \bestc{0.72} & \bestc{1.17} \\
\bottomrule
\end{tabular}\end{adjustbox}
\end{wraptable}
\paragraph{Testing pixel content and sub-patch position.}
The first group of \cref{tab:ablation} isolates the two inputs of the pixel branch, namely the RGB content and the sub-patch position given by $\mathrm{PE}$, $e_h$, and the cell--head pairing.
The branch alone with zero inputs and no positions (\emph{neither}) barely changes the results of \ftbase{}, and adding positions alone slightly hurts pose.
Real pixels without positions add 1.6 points of AUC@3\dg{} over \emph{neither}, while combining pixels with sub-patch positions raises the gain to 5.3 points and gives the lowest depth and boundary errors among all variants.

\subsection{Ablation studies}
\label{sec:ablation}

The remaining groups of \cref{tab:ablation} ablate each component under the same 40-epoch protocol.
\textbf{Bidirectional exchange.} Removing the write-back from heads to cells loses 87\% of the AUC@3\dg{} gain and also hurts depth, so the cells must absorb cross-view context rather than only condition attention.
\textbf{Match injection.} Feeding explicit intermediate matches into the patch tokens recovers only 15\% of the AUC@3\dg{} gain and degrades depth, in line with our analysis in \cref{sec:gap}.

\textbf{Sub-patch granularity.} Sharing one averaged cell across all heads falls below \ftbase{}, which suggests that the gain comes from per-head spatial specificity rather than from extra pixel features.
\textbf{Auxiliary supervision.} Without $\mathcal{L}_{\mathrm{aux}}$, \ours{} keeps 86\% of its AUC@3\dg{} gain but has higher depth error, so the auxiliary loss mainly sharpens local depth while the bidirectional exchange \mbox{drives the pose improvement.}

\subsection{Transfer to Depth Anything 3}
\label{sec:exp:transfer}
To test whether the design generalizes beyond \vggto{}, we add the same pixel stream and bidirectional exchange to DA3-Giant~\cite{lin2025da3}, using a $4{\times}6$ cell grid for its 24 heads and $14{\times}14$ patches, and fine-tune it from the official weights on our data for 40 epochs.
Layer-level details are given in \cref{sec:s:arch}.

As with \vggto{}, plain fine-tuning lowers pose accuracy at the strict 3\dg{} threshold, which we attribute to differences between our data curation and the unreleased pipeline behind the official checkpoint.

\Needspace{.56\textheight}
\noindent
\begin{minipage}{\linewidth}
\captionsetup{type=table}
\begin{minipage}{\linewidth}
\captionsetup{type=table}
\caption{\textbf{Factorial tests and ablations of \ours.} 40-epoch schedule in \cref{sec:exp:setup}. We report mean pose AUC (\%) and $\text{AbsRel}\;({\times}100)$ on the \vggto suite in \cref{tab:suite} and mean boundary AbsRel (\%) in \cref{tab:edge}.}
\label{tab:ablation}
\centering\pvgtTableFont
\renewcommand{\arraystretch}{1.0}
\setlength{\tabcolsep}{1.4pt}
\begin{tabular*}{\linewidth}{@{\extracolsep{\fill}}lcccc@{}}
\toprule
\multirow{2}{*}[-0.25ex]{Variant} & \multicolumn{3}{c}{Suite (mean of 6)} & Boundary \\
\cmidrule(lr){2-4}\cmidrule(lr){5-5}
 & @3\dg$\uparrow$ & @30\dg$\uparrow$ & AbsRel$\downarrow$ & Rel$\downarrow$ \\
\midrule
\ftbase (no pixel branch) & 43.17 & 83.31 & 6.35 & 9.17 \\
\midrule
\multicolumn{5}{@{}l}{\emph{Pixel branch input: RGB and sub-patch positions}}\\
\quad neither & 43.66 & 83.28 & 6.17 & 9.02 \\
\quad positions only & 43.09 & 81.75 & 6.20 & 9.16 \\
\quad pixels only & 45.30 & 84.11 & 5.31 & \scnd{8.29} \\
\midrule
\multicolumn{5}{@{}l}{\emph{Two-way interaction}}\\
\quad one-way only (no context update) & 43.93 & 82.41 & 5.29 & 8.84 \\
\midrule
\multicolumn{5}{@{}l}{\emph{How pixel evidence enters global attention}}\\
\quad explicit matches fed to tokens & 44.05 & 84.36 & 6.54 & 9.80 \\
\quad all heads share the average cell & 41.72 & 77.60 & 6.49 & 9.41 \\
\midrule
\multicolumn{5}{@{}l}{\emph{Training}}\\
\quad without auxiliary matching loss & \scnd{48.12} & \scnd{84.58} & \scnd{5.11} & 8.34 \\
\midrule
\oursrow \ours (full) & \bestc{48.93} & \bestc{85.63} & \bestc{4.03} & \bestc{7.94} \\
\bottomrule
\end{tabular*}
\end{minipage}

\par\vspace{20pt}
\captionsetup{type=table,skip=5.2pt}
\caption{\textbf{Transfer to DA3-Giant.} Means over \cref{tab:suite} after 40-epoch fine-tuning from DA3-Giant-1.1~\cite{lin2025da3}, with poses from its ray head. Per-dataset results are in \cref{tab:s:da3transfer}.}
\label{tab:da3transfer}
\centering\pvgtTableFont
\setlength{\tabcolsep}{3.2pt}
\begin{tabular*}{\linewidth}{@{\extracolsep{\fill}}lcccc@{}}
\toprule
\multirow{2}{*}[-0.25ex]{Method} & \multicolumn{2}{c}{Pose AUC (\%)} & \multicolumn{2}{c}{Depth} \\
\cmidrule(lr){2-3}\cmidrule(lr){4-5}
 & @3\dg$\uparrow$ & @30\dg$\uparrow$ & $\delta_{1.25}\uparrow$ & AbsRel$\downarrow$ \\
\midrule
DA3-Giant-1.1~\cite{lin2025da3} & \scnd{45.9} & 81.6 & 95.4 & 0.054 \\
DA3-FT & 42.5 & \scnd{82.8} & \scnd{95.7} & \scnd{0.051} \\
\midrule
\oursrow DA3 + \ours & \bestc{48.8} & \bestc{85.3} & \bestc{95.9} & \bestc{0.047} \\
\bottomrule
\end{tabular*}
\end{minipage}\par\medskip
\cref{tab:da3transfer} shows that DA3 with \ours{} outperforms both DA3-FT and the official model in mean pose and depth accuracy, raising mean AUC@3\dg{} from 45.9 to 48.8, or 6.3 points above DA3-FT.
On individual datasets, it improves pose over DA3-FT everywhere but remains below the official model in AUC@3\dg{} on NRGBD and ETH3D, and its depth error on ETH3D is higher, as reported in \cref{tab:s:da3transfer}.

\subsection{Efficiency}
\label{sec:exp:cost}

We profile \ours{} against \vggto-1B on four $416{\times}416$ views with the same attention backend and measurement protocol.
\ours{} adds 9.52M parameters, or 0.8\%, and increases inference latency by 25\% with almost no change in peak memory.
Most of this overhead comes from the pixel stream in the encoder.
Within it, our local pixel--patch exchange uses about $100{\times}$ fewer parameters than a TNT-style interface~\cite{han2021tnt} of comparable latency and memory, and \cref{tab:s:cost} gives the full breakdown.

\paragraph{Using pixels better versus adding pixels.}
\cref{sec:underuse} shows that upsampling the input alone can improve \vggto{}, so we ask whether spending more compute on larger inputs can match \ours{}.
We upsample the ten-frame inputs of \vggto{} and \ftbase{} from the 416 budget to 480, which raises their inference time by 34\%, comparable to the 42\% overhead of \ours{} at the native budget.

As shown in \cref{tab:upsample}, upsampling raises AUC@3\dg{} on 7 Scenes and Sintel but lowers it on ETH3D and DyCheck, so the mean AUC@3\dg{} of the upsampled models reaches at most 44.3, compared with 48.0 for \ours{}, and depth barely changes.

At a similar latency and with lower peak memory, \ours{} achieves clearly higher mean pose accuracy and lower depth error than the upsampled \ftbase{}, which shares its training data and schedule, although the upsampled baselines remain stronger on 7 Scenes pose, as does the upsampled \vggto{} on TUM-Dyn.\ and NRGBD.

\Needspace{.29\textheight}
\begin{wraptable}[12]{R}{.62\textwidth}
\caption{\textbf{Comparison with input upsampling.} Evaluated on the six-dataset suite with 10 frames per scene at the native 416 budget rather than longest-side 512 in \cref{tab:suite}; $416{\to}480$ bicubically upsamples the 416-budget inputs without retraining.}
\label{tab:upsample}
\centering
\pvgtTableFont
\setlength{\tabcolsep}{1.2pt}
\begin{tabular*}{\linewidth}{@{\extracolsep{\fill}}lccccccc@{}}
\toprule
\multirow{2}{*}[-0.25ex]{Method} & \multirow{2}{*}[-0.25ex]{Input} & \multicolumn{4}{c}{Mean of 6} & \multicolumn{2}{c}{Cost}\\
\cmidrule(lr){3-6}\cmidrule(lr){7-8}
 & & @3\dg$\uparrow$ & @30\dg$\uparrow$ & AbsRel$\downarrow$ & $\delta_{1.25}\uparrow$ & ms$\downarrow$ & GiB$\downarrow$ \\
\midrule
\vggto{} & 416 & 43.4 & 83.7 & 0.064 & 95.3 & \scnd{152.4} & \bestc{5.60} \\
\vggto{} & 416$\to$480 & \scnd{44.3} & \scnd{84.0} & 0.063 & 95.4 & 204.9 & 5.94 \\
\midrule
\ftbase & 416 & 41.9 & 83.1 & 0.060 & 95.3 & \bestc{152.2} & \bestc{5.60} \\
\ftbase & 416$\to$480 & 43.2 & 83.4 & \scnd{0.059} & \scnd{95.5} & 204.9 & 5.94 \\
\midrule
\oursrow \ours (ours) & 416 & \bestc{48.0} & \bestc{86.2} & \bestc{0.037} & \bestc{97.2} & 216.9 & \scnd{5.80} \\
\bottomrule
\end{tabular*}
\par\vspace{6pt}
\end{wraptable}

Since the baselines are not retrained at the higher resolution, this comparison contrasts feeding more pixels at inference with making better use of the native pixels at the original input resolution.

\section{Conclusion}
\label{sec:conclusion}

We presented \ours{}, which brings sub-patch pixel detail into feed-forward 3D reconstruction without increasing the input resolution or global token count.
By coupling a context-aware pixel stream with patch encoding and repurposing existing attention heads as spatially anchored sub-patch channels, \ours{} consistently improves camera pose and dense depth across the \vggto{} benchmark suite and transfers effectively to DA3-Giant over matched fine-tuning.

\paragraph{Limitations and future work.}
Our curation and preprocessing of the training data are simpler than those of the \vggto{} authors.
When we loaded their released weights and training code and continued training on our processed data, most metrics dropped rather than improved, as seen in \ftbase{}, suggesting that better-curated training data would likely bring \ours{} further gains.
We used the same training domains as the fine-tuned baseline. The observed gains primarily reflect improved geometric precision on the evaluated benchmarks. Whether \ours{} also generalizes better to previously unseen domains remains an open question.
In terms of computational cost, \ours{} increases forward-pass latency by approximately 25\% and 42\% in the four- and ten-view profiles, respectively. On the DA3 benchmark, its point-cloud F1 on ETH3D is 74.5\% compared with 76.5\% for \vggto{}.
In future work, we hope to reduce the encoder-side pixel-stream overhead and combine complementary design choices from VGGT~\cite{wang2025vggt}, \vggto~\cite{wang2026vggtomega}, $\pi^3$~\cite{wang2025pi3}, $\pi^4$~\cite{wang2026pi4}, and DA3~\cite{lin2025da3} into a unified open-source model.

\section*{Acknowledgments}
The authors used large language models (OpenAI ChatGPT, Anthropic Claude, and Google Gemini) solely for language editing and polishing of the author-written manuscript, as well as routine code debugging. All AI-assisted edits were thoroughly reviewed by the authors, who take full responsibility for the content of the paper.

\FloatBarrier
\Needspace{5\baselineskip}
\begingroup
\beginappendix
\crefalias{section}{appendix}
\crefalias{subsection}{subappendix}
\setlength{\parskip}{3.9pt plus 1pt minus 0.8pt}
\linespread{.982}\selectfont

\section{Details of the motivation analyses}
\label{sec:s:analysis}

All analyses in this section use the frozen official \vggto{} checkpoint~\cite{wang2026vggtomega} \mbox{unless stated otherwise.}

\paragraph{Image pairs.}
The correspondence and layer analyses of \cref{sec:gap} of the main paper use 1{,}000 pairs: 334 pairs from 120 \mvs~\cite{huang2018deepmvs} scenes, 333 pairs from 333 \blended~\cite{yao2020blendedmvs} scenes, and 333 pairs from 74 \tartan~v2~\cite{wang2020tartanair} environments (527 scene clusters).
Pairs are stratified over near, mid, and far frame gaps and are not filtered by model performance.
Ground truth is synthetic for \mvs and \tartan and photogrammetric for \blended.

\subsection{Resolution versus information}

\paragraph{Sampling and input arms.}
With a fixed random seed, we draw 30 distinct scene clusters per dataset from the pair manifest above and one pair per scene (90 pairs).
Each pair is run under six inputs (540 FP32 forward passes, without autocast or TF32).
Following \vggto, 224, 416, and 512 denote aspect-preserving pixel budgets with sides rounded to multiples of the 16-pixel patch.
Native arms resize the high-resolution source directly; upsampled arms ($224{\to}416$, $224{\to}512$, $416{\to}512$) bicubically upsample the already resized low-budget RGB tensor, which changes the token count and output grid but adds no source detail.

\paragraph{Scoring.}
All arms are scored on the common 512-budget GT grid after bilinear resizing of the predicted depth, with one median GT-to-prediction scale per pair and no shift.
Boundary pixels are those whose neighboring valid GT depths differ by a ratio above 1.1, dilated by 1\% of the shorter image side.
Paired contrasts use 2{,}000 paired-scene bootstrap resamples within each dataset (unadjusted 95\% intervals).
\cref{tab:s:respan} reports all arms.
Scoring both $224$ and $224{\to}512$ predictions on the 224-budget grid instead keeps reductions of 34.8\%\ci{-7.07}{-5.49}, 33.1\%\ci{-3.71}{-2.36}, and 21.6\%\ci{-7.46}{-4.61} on the three datasets (intervals on the paired difference in percentage points; one \tartan pair has an empty boundary mask at 224, leaving 29 pairs).

\begin{table}[!htbp]
\caption{\textbf{Input-size study on frozen \vggto: boundary AbsRel (\%).} 90 pairs, 30 per dataset; the last row checks \tartan depth support. Differences are in percentage points with 95\% bootstrap intervals; Rel.\ denotes relative reduction. Native 512 gives 12.23, 8.05, 20.92, and 20.10, differing from $416{\to}512$ by $+0.19$\ci{+0.08}{+0.30}, $+0.14$\ci{-0.01}{+0.34}, $-0.18$\ci{-0.78}{+0.48}, and $-0.23$\ci{-0.83}{+0.43}.}
\label{tab:s:respan}
\centering\pvgtTableFont
\setlength{\tabcolsep}{2.15pt}
\begin{adjustbox}{max width=\linewidth}
\begin{tabular}{@{}l*{9}{c}@{}}
\toprule
\multirow{2}{*}[-0.25ex]{Dataset}
 & \multicolumn{5}{c}{Boundary AbsRel (\%)$\downarrow$}
 & \multicolumn{2}{c}{From a 224 source}
 & \multicolumn{2}{c}{From a 416 source} \\
\cmidrule(lr){2-6}\cmidrule(lr){7-8}\cmidrule(lr){9-10}
 & \makecell{Native\\224} & $224{\to}416$ & $224{\to}512$
 & \makecell{Native\\416} & $416{\to}512$
 & Difference (pp) & Rel.
 & Difference (pp) & Rel. \\
\midrule
\mvs & 20.34 & 13.61 & 12.98 & 13.24 & 12.04 & $-7.35$\ci{-8.31}{-6.37} & 36.2\% & $-1.20$\ci{-1.42}{-0.98} & 9.0\% \\
\blended & 10.88 & 8.34 & 7.88 & 9.10 & 7.91 & $-3.00$\ci{-3.80}{-2.30} & 27.6\% & $-1.20$\ci{-1.75}{-0.72} & 13.2\% \\
\tartan & 28.20 & 22.19 & 21.61 & 21.38 & 21.09 & $-6.59$\ci{-8.69}{-4.88} & 23.4\% & $-0.29$\ci{-1.10}{+0.78} & 1.4\% \\
\tartan ($z<100$\,m) & 27.20 & 21.37 & 20.87 & 20.52 & 20.33 & $-6.33$\ci{-8.56}{-4.58} & 23.3\% & $-0.19$\ci{-0.99}{+0.86} & 0.9\% \\
\bottomrule
\end{tabular}
\end{adjustbox}
\end{table}

\subsection{Intermediate correspondences}

\paragraph{Probes.}
Attention probes take the soft-argmax over target-frame patch coordinates with the attention head selected on training folds; token probes take the soft-argmax over patch-token cosine similarities with a temperature selected on training folds.
Geometry-implied correspondences unproject each query with the predicted depth and transfer it with the predicted cameras.
\cref{tab:s:gap} compares both.
The final depth and cameras imply matches within 1.1--7.1\px (0.07--0.44 patches), whereas the best intermediate readout (L16 tokens) stays at 17.0--39.8\px.
On a synthetic homography control, discrete top-1 retrieval at group~23 reaches 5.8\px and its top-4 candidates contain the GT match for 90\% of queries, whereas the soft-argmax readout yields 67\px; late-layer readouts thus degrade mainly in continuous localization.

\begin{wraptable}{r}{.59\textwidth}
\caption{\textbf{Correspondences from intermediate layers vs.\ final geometry.} Frozen \vggto at the 416 budget, bidirectional queries with valid GT support. Probe heads and temperatures are selected on~training~folds.}
\label{tab:s:gap}
\centering\pvgtTableFont
\renewcommand{\arraystretch}{1.03}
\setlength{\tabcolsep}{1.8pt}
\begin{tabular*}{\linewidth}{@{\extracolsep{\fill}}lccc@{}}
\toprule
Pair-median EPE (px)$\downarrow$ & \mvs & \blended & \tartan \\
\midrule
Zero displacement & 136.3 & 197.0 & 146.9 \\
L12 attention, soft-argmax & 29.7 & 78.7 & 62.9 \\
L12 tokens, cosine & 25.3 & 81.2 & 66.5 \\
L16 tokens, cosine & 17.0 & 39.0 & 39.8 \\
L20 tokens, cosine & 42.0 & 68.3 & 70.5 \\
L23 tokens, cosine & 69.4 & 88.7 & 98.6 \\
\midrule
Final depth + pose (implied) & 1.1 & 3.4 & 7.1 \\
\bottomrule
\end{tabular*}
\end{wraptable}

\paragraph{Attention maps in \cref{fig:attention_diagnostic} of the main paper.}
For each query, the full-key attention probabilities of all 16 heads are averaged before the argmax over the target image.
The top panel uses a fixed query from \mvs with $560{\times}320$ inputs; its target peak is 44.2\px from GT at layer~12 and 131.0\px at layer~24.
The bottom panel reports the share of peaks within 1\% of the image diagonal from GT, over queries visible in both views, with six pairs per dataset weighted equally.
Layer indices are one-based aggregator groups, and all 19 groups with global patch attention are plotted in \cref{fig:attention_diagnostic} of the main paper.

\paragraph{Removing the final aggregator group.}
The increase of mean rotation error from 5.78\dg to 10.11\dg reported in \cref{sec:gap} of the main paper compares the full 24-group aggregator with its 23-group prefix on all 1{,}000 pairs, using the frozen camera head.
Averaging pairs within each dataset and weighting the datasets equally, the paired increase is 4.33\dg\ci{4.03}{4.63} over 2{,}000 dataset-stratified scene-cluster bootstrap draws.

\Needspace{4\baselineskip}
\subsection{Correspondence injection}

Both injection variants act right after the global self-attention layer of aggregator group~12.
For up to 256 query points per frame, they extract correspondences with stride-4 CNN features and project the matched target features back into the source patch tokens through a zero-initialized linear layer.

\Needspace{.29\textheight}
\begin{wraptable}{r}{.54\textwidth}
\caption{\textbf{Directly supervising the intermediate matches of \fbhard.} Both runs start from the pilot \fbhard checkpoint and take 256 updates with matched batch order, augmentations, and learning rate. All metrics are evaluated on 54 validation pairs, of which 48 have valid GT tracks for the matching metrics.}
\label{tab:s:supervision}
\centering\pvgtTableFont
\renewcommand{\arraystretch}{1.03}
\setlength{\tabcolsep}{4pt}
\begin{tabular*}{\linewidth}{@{\extracolsep{\fill}}lccc@{}}
\toprule
& Start & Control & CE\,+\,NLL \\
\midrule
Match EPE (px)$\downarrow$ & 48.3 & 47.9 & \bestc{31.7} \\
GT patch in top-4 (\%)$\uparrow$ & 42.1 & 42.2 & \bestc{53.2} \\
PCK@3\px (\%)$\uparrow$ & 1.9 & 1.8 & \bestc{9.3} \\
\midrule
Rot.\ err.\ mean (\dg)$\downarrow$ & \bestc{0.56} & 0.73 & 1.47 \\
Rot.\ err.\ median (\dg)$\downarrow$ & \bestc{0.15} & 0.24 & 0.16 \\
Shared-scale AbsRel (\%)$\downarrow$ & \bestc{3.92} & 4.61 & 4.97 \\
\bottomrule
\end{tabular*}
\end{wraptable}

\fbhard searches inside the four most-attended target patches~\cite{sun2021loftr,wang2024efficientloftr}; \fbsoft refines four differentiable hypotheses with a Gauss--Newton step~\cite{lindenberger2021pixsfm,edstedt2024roma}.
These pilot runs fine-tune \vggto on nine synthetic domains (MatrixCity, \mvs, Spring, \mbox{\tartan}, TartanGround, UnrealStereo4K, DynamicReplica, Hypersim, and Virtual KITTI~2).
At the 40k-update pilot checkpoint, the top-4 target patches of \fbhard contain the GT patch for 42.1\% of queries (\cref{tab:s:supervision}), whereas the union of the bounding rectangles spanned by their fine sampling sites contains the GT correspondence for only 25.1\%.
Both figures are domain-macro averages over the same 48 validation pairs with valid geometric tracks.
The best \fbsoft hypothesis stays 36--56\px from GT.
When the intermediate matches of \fbhard are supervised directly in \cref{tab:s:supervision}, matching improves, but depth degrades on 37 of the 54 validation pairs.

\section{Architecture specification}
\label{sec:s:arch}

We give the layer definitions and LayerNorm ($\mathrm{LN}$) placement of \ours on \vggto-1B ($M{=}16$), complementing Secs.~\labelcref{sec:method} and~\labelcref{sec:exp:transfer} of the main paper; $\mathrm{Concat}$ is channel-wise concatenation.

\paragraph{Pixel stem and positional encoding.}
The stem has three $3{\times}3$ convolutions (stride 1, padding 1, GELU) with channels $3{\to}16{\to}32{\to}32$ at full resolution.
For local coordinates $(r,c)\in\{0,\dots,15\}^2$, $\mathrm{PE}(r,c)=\mathrm{Concat}(\gamma(r),\gamma(c))\in\mathbb{R}^{32}$ in \cref{eq:pos} of the main paper, with $\gamma(t)=[\sin(t\omega_k),\cos(t\omega_k)]_{k=0}^{7}$ and $\omega_k=10000^{-k/8}$.

\paragraph{Encoder exchange.}
After DINOv3 blocks 5, 12, 18, and 24, \cref{eq:local} of the main paper is applied to each patch~$n$ as
\begin{equation}
\begin{gathered}
s_n',\,P_n' = \mathrm{LocalBlock}(W_{\downarrow}\mathrm{LN}(x_n),\,P_n),\\
x_n \leftarrow x_n+W_{\uparrow}s_n',
\end{gathered}
\end{equation}
where $W_{\downarrow}\colon\mathbb{R}^{1024}\to\mathbb{R}^{32}$, and $\mathrm{LocalBlock}$ is a pre-norm transformer block (width 32, two heads, MLP ratio 2) over the $1{+}256$ tokens of the patch.
The pixel features are then reassembled into $P$ and mixed across patch borders by the residual update $P\leftarrow P+\mathrm{DWConv}_{3\times3}(\mathrm{LN}(P))$.

\paragraph{Cells.}
Following \cref{eq:pack} of the main paper, each $4{\times}4$ cell $P_{n,h}\in\mathbb{R}^{4\times4\times32}$ gives $u_{n,h}=\mathrm{MLP}(\mathrm{LN}(\mathrm{Flatten}(P_{n,h})))+e_h$, using a two-layer GELU MLP with hidden width 128 and output width 64.
For other head counts, each patch can be partitioned or pooled into $M$ cells, \eg, a $4{\times}8$ grid of $4{\times}2$-pixel cells for $M{=}32$; when $M$ does not tile the patch, adaptive pooling or cells shared by head groups apply.

\paragraph{Cell--head exchange.}
With $\bar x_n=\mathrm{LN}(x_n)$ the pre-norm input of a modified global layer, Eqs.~\labelcref{eq:fold}, \labelcref{eq:qkv}, and~\labelcref{eq:writeback} of the main paper read
\begin{gather}
f_{n,h} = \mathrm{LN}(\mathrm{Concat}((W_s\bar x_n)_h,\;A_h\,\mathrm{LN}(u_{n,h}))),\\
(q,k,v)_{n,h} \leftarrow (q,k,v)_{n,h}+B_h f_{n,h},\\
u_{n,h} \leftarrow u_{n,h}+C_h\,\mathrm{LN}(o_{n,h}),
\end{gather}
with $W_s\colon\mathbb{R}^{1024}\to\mathbb{R}^{512}$ split into 16 slices of 32 dimensions and zero-initialized $B_h$, $C_h$.
The Q/K residuals are added before the native query/key normalization.
Camera and register tokens receive no residuals but attend to the cell-conditioned keys and values of the patch tokens.

\paragraph{Parameters.}
Of the 9.52M added parameters, 9.07M are the head-wise projections ($W_s$, $A_h$, $B_h$, $C_h$) of the 11 global layers, 0.32M the pixel stem and four $\mathrm{LocalBlock}$s, 0.08M the cell MLP and $e_h$, \mbox{and 0.04M the dense-head residual paths.}

\paragraph{Comparison with CARVE.}
CARVE~\cite{xu2026carve} injects a high-resolution stream into the patch tokens by per-frame cross-attention before the multi-view transformer: the fusion is one-way, happens once, and sees a single view.
In \ours, fine evidence enters inside the cross-view global layers: each cell conditions the queries, keys, and values of its own head and is updated by that head's output in each of 11 layers, so pixel evidence both steers cross-view aggregation and accumulates its result, without adding tokens.
The one-way variant in \cref{tab:ablation} of the main paper isolates the second direction.

\paragraph{Transfer to DA3-Giant in \cref{sec:exp:transfer} of the main paper.}
DA3-Giant has 40 blocks with 24 heads and $14{\times}14$ patches (blocks indexed from 1).
The pixel stream keeps 32 channels per pixel and interacts with patch tokens after blocks 5, 12, 18, and 24; each stage applies 2-head attention between the 196 pixels of a patch and its summary token, followed by a $3{\times}3$ depthwise convolution across patch boundaries.
After block 24, each patch is divided into a $4{\times}6$ grid of equal-area cells, each obtained by area-weighted pooling over the pixels it overlaps (a pixel cut by a cell boundary contributes to both cells in proportion to the overlap), which are projected to 64 channels and bound in row-major order to the 24 heads.
Cross-view exchange runs inside blocks 26, 28, \ldots, 40: each head concatenates its 32-channel patch context with its cell feature to form residuals added to the native queries, keys, and values, and blocks 26--38 also write the head outputs back to their cells.
The global token sequence is unchanged; the native depth and ray heads still read blocks 20, 28, 34, and 40, the camera decoder reads block 40, and the auxiliary matching loss uses the final pixel-stream features.

\section{Auxiliary correspondence loss}
\label{sec:s:aux}

For sampled ordered frame pairs $(i,j)$, query pixels $x_q$ of frame~$i$ are unprojected with GT depth and projected into frame~$j$ at $y_q$.
With L2-normalized features $\phi$ bilinearly sampled from the encoder pixel map $P$, integer candidates $y$ in a $7{\times}7$ window $\mathcal{W}$ are scored by $p_q(y)=\mathrm{softmax}_{y\in\mathcal{W}}(\phi_i(x_q)^\top\phi_j(y)/\tau)$, and
\begin{equation}
\begin{gathered}
\mathcal{L}_{\mathrm{aux}} = \mathrm{KL}(t_q\,\|\,p_q),\\
t_q(y) = \textstyle\prod_{a=1}^{2}\max(0,1-|y_a-y_{q,a}|),
\end{gathered}
\end{equation}
where $t_q$ is the bilinear target on the four pixels around $y_q$.
The window is centered at $\mathrm{round}(y_q)+\delta$ with a random integer $\delta\in\{-2,\dots,2\}^2$ per query, chosen so that the four target pixels lie inside $\mathcal{W}$; out-of-image pixels are masked.
We use $\tau{=}0.1$, up to 512 queries per pair, and weight 0.025.
Random window shifts vary the position of the target within the candidate window, so that it does not always lie at the window center.
The KL objective rewards probability mass assigned to the bilinear target.

\paragraph{GT filtering.}
A query is kept only if it passes five checks: (1) local depth continuity in a $3{\times}3$ neighborhood; (2) visibility, \ie, the reprojected depth agrees with the target depth within 1\%; (3) forward--backward cycle error below 0.5\px; (4) singular values of the local warp Jacobian in $[1/3,3]$; and (5) $\mathrm{NCC}\ge0.5$ over $5{\times}5$ grayscale patches when both are textured (standard deviation $\ge0.02$).
We sample 8 ordered pairs per sequence (up to 32 per batch) and oversample candidate pixels by a factor of eight.

\section{Controls in \texorpdfstring{\cref{tab:ablation}}{Tab.~\getrefnumber{tab:ablation}} of the main paper}
\label{sec:s:controls}

\paragraph{Carriers of sub-patch position.}
Sub-patch location reaches the model through (i) $\mathrm{PE}(r,c)$, (ii) the row-major order of the 16 pixels flattened in each cell, (iii) $e_h$, and (iv) the fixed pairing of \mbox{cell~$h$ with head~$h$ across patches and layers.}

\paragraph{Pixel-branch input rows.}
The three rows in the first group of \cref{tab:ablation} of the main paper, together with \ours (full), share the full architecture and parameter count.
Removing RGB input (\emph{neither} and \emph{positions only}) feeds an all-zero tensor to the pixel stem.
Removing sub-patch positions (\emph{neither} and \emph{pixels only}) sets $\mathrm{PE}$ and $e_h$ to zero and, for each patch in each forward pass (training and evaluation), draws a random permutation $\sigma_n$ of the 16 cells, shared by the 11 modified layers of that pass, so that cell $\sigma_n(h)$ conditions head~$h$ and receives its update.
Each cell thus talks to one head per pass, but a head no longer corresponds to a fixed location.
The within-cell pixel order and the spatial grid of the dense head remain, so this control removes explicit position codes and the fixed pairing, not all spatial information in the network.

\paragraph{Component ablation rows.}
\emph{One-way only} omits the cell update of \cref{eq:writeback} of the main paper, so all 11 layers read the encoder cells of \cref{eq:pack} of the main paper.
\emph{Explicit matches fed to tokens} replaces the cell--head exchange with \fbhard from \cref{sec:s:analysis}.
\emph{All heads share the average cell} feeds every head $\frac{1}{16}\sum_{j}u_{n,j}$ instead of $u_{n,h}$, which keeps the input deterministic but removes the differences between heads.
\emph{Without auxiliary matching loss} sets the weight of $\mathcal{L}_{\mathrm{aux}}$ to zero.
All rows share the 49-domain data, initialization, batch order, and 40-epoch schedule.

\section{Training details}
\label{sec:s:training}

\paragraph{Data.}
\cref{tab:s:data} lists the 49 training datasets.

Each dataset has its own reader followed by shared processing; a sample is kept only if every frame has RGB, depth, intrinsics, and pose.
For datasets annotated by SfM or multi-view reconstruction, depth is filtered with a multi-view consistency check and sequences with too few valid depth pixels are dropped, following~\cite{wang2026vggtomega}.
GT geometry is normalized per sequence before the loss, as in \vggto.
No scene from any evaluation benchmark is used for training; for datasets with official splits, only the training split is used.
Whether evaluation scenes appeared in the pretraining data of the public \vggto checkpoint cannot be verified externally; this affects \ftbase and \ours equally.

\begin{table}[!htbp]
\caption{\textbf{The 49 training datasets.} Replica and its vMAP renderings are separate rendered releases of the Replica scenes and are counted as two sources.}
\label{tab:s:data}
\centering\pvgtTableFont
\setlength{\tabcolsep}{3pt}
\begin{tabularx}{\linewidth}{@{}l>{\raggedright\arraybackslash}X@{}}
\toprule
Category & Datasets \\
\midrule
Simulated and synthetic scenes (18) & MatrixCity~\cite{li2023matrixcity}, TartanGround~\cite{patel2025tartanground}, EDEN~\cite{le2021eden}, Infinigen Nature~\cite{raistrick2023infinigen}, MVS-Synth~\cite{huang2018deepmvs}, Spring~\cite{mehl2023spring}, TartanAir v2~\cite{wang2020tartanair}, UnrealStereo4K~\cite{tosi2021smdnets}, Aria Synthetic Environments~\cite{avetisyan2024scenescript}, ParallelDomain-4D~\cite{vanhoorick2024gcd}, MegaSynth~\cite{jiang2025megasynth}, Mid-Air~\cite{fonder2019midair}, SceneNet RGB-D~\cite{mccormac2017scenenet}, StaticThings3D~\cite{schroppel2022robustmvd}, Infinigen Indoors~\cite{raistrick2024infinigenindoors}, OmniWorld-Game~\cite{zhou2026omniworld}, TRELLIS~\cite{xiang2025trellis}, Virtual KITTI 2~\cite{cabon2020vkitti2,gaidon2016virtual} \\
\addlinespace
Robotics, humans, and dynamic scenes (10) & PointOdyssey~\cite{zheng2023pointodyssey}, Syn4D~\cite{jiang2026syn4d}, RoboLab~\cite{yang2026robolab}, Robo Colosseum~\cite{pumacay2024colosseum}, BEDLAM~\cite{black2023bedlam}, BEHAVIOR-1K~\cite{li2023behavior1k}, SEED4D~\cite{kastingschafer2025seed4d}, RLBench~\cite{james2019rlbench}, SAIL-VOS 3D~\cite{hu2021sailvos}, SynPick~\cite{periyasamy2021synpick} \\
\addlinespace
Scanned and captured scenes (11) & BlendedMVS~\cite{yao2020blendedmvs}, Replica~\cite{replica19arxiv}, Replica (vMAP renderings)~\cite{kong2023vmap}, Habitat~\cite{savva2019habitat}, HOI4D~\cite{liu2022hoi4d}, Xperience~\cite{xperience_10m}, Aria Digital Twin~\cite{pan2023adt}, Taskonomy~\cite{zamir2018taskonomy}, HOT3D~\cite{banerjee2025hot3d}, WildRGB-D~\cite{xia2024wildrgbd}, ARKitScenes~\cite{dehghan2021arkitscenes} \\
\addlinespace
Outdoor and driving scenes (5) & Waymo~\cite{sun2020waymo}, Argoverse~1~\cite{chang2019argoverse}, Argoverse~2~\cite{wilson2021argoverse2}, MPSD~\cite{antequera2020mpsd}, Mapillary Metropolis~\cite{mapillary2025metropolis} \\
\addlinespace
Training splits only (5) & Hypersim~\cite{roberts2021hypersim}, DynamicReplica~\cite{karaev2023dynamicstereo}, Co3Dv2~\cite{reizenstein2021co3d}, ScanNet~\cite{dai2017scannet}, DDAD~\cite{guizilini2020ddad} \\
\bottomrule
\end{tabularx}
\end{table}

\paragraph{Schedule.}
Each epoch has 1{,}000 updates; the main models are trained for 80 epochs (80k updates) and the ablations and the DA3 transfer for 40 epochs, with otherwise identical settings.
The base learning rate is $10^{-5}$ with warmup over the first 5\% of updates.
Training images use the aspect-preserving 416 pixel budget of \vggto, \ie, their pixel count is close to $416{\times}416$ rather than a fixed $416{\times}416$ size.
Training sequences contain 2--32 frames.
\ftbase and \ours share the batch order, schedule, resolutions, and random seeds, and at evaluation they follow the same input policy as all other methods on each benchmark, as detailed in \cref{sec:s:protocol}.

\paragraph{Learning-rate groups.}
The default \vggto optimizer assigns parameters whose names match the DINOv3 patch-embedding prefix to a $0.1{\times}$ learning-rate group.
Because the encoder pixel stream lives in this namespace, name matching would train the new layers at the slow rate.
We use three groups: pretrained aggregator and heads ($1{\times}$), pretrained DINOv3 ($0.1{\times}$), and all new \ours parameters ($1{\times}$).

\begin{table}[!htbp]
\caption{\textbf{Transfer to DA3-Giant: per-dataset results.} Per-dataset breakdown of \cref{tab:da3transfer} of the main paper on the six-dataset suite after 40-epoch fine-tuning from DA3-Giant-1.1~\cite{lin2025da3}, reading poses from its ray head.}
\label{tab:s:da3transfer}
\centering
\pvgtTableFont
\setlength{\tabcolsep}{1.02pt}
\begin{adjustbox}{max width=\linewidth}\begin{tabular}{@{}l *{7}{cc}@{}}
\toprule
\multirow{2}{*}[-0.25ex]{\emph{Camera pose: AUC (\%)}} & \multicolumn{2}{c}{7 Scenes} & \multicolumn{2}{c}{NRGBD} & \multicolumn{2}{c}{ETH3D} & \multicolumn{2}{c}{DyCheck} & \multicolumn{2}{c}{Sintel} & \multicolumn{2}{c}{TUM-Dyn.} & \multicolumn{2}{c}{Mean}\\
\cmidrule(lr){2-3}\cmidrule(lr){4-5}\cmidrule(lr){6-7}\cmidrule(lr){8-9}\cmidrule(lr){10-11}\cmidrule(lr){12-13}\cmidrule(lr){14-15}
 & @3\dg$\uparrow$ & @30\dg$\uparrow$ & @3\dg$\uparrow$ & @30\dg$\uparrow$ & @3\dg$\uparrow$ & @30\dg$\uparrow$ & @3\dg$\uparrow$ & @30\dg$\uparrow$ & @3\dg$\uparrow$ & @30\dg$\uparrow$ & @3\dg$\uparrow$ & @30\dg$\uparrow$ & @3\dg$\uparrow$ & @30\dg$\uparrow$ \\
\midrule
DA3-Giant-1.1~\cite{lin2025da3} & 28.1 & \scnd{84.1} & \bestc{95.8} & \bestc{99.5} & \bestc{53.7} & \scnd{80.9} & 54.3 & 90.5 & 21.5 & 62.5 & 21.9 & 72.2 & \scnd{45.9} & 81.6 \\
DA3-FT & \scnd{28.3} & 83.9 & 79.3 & 97.7 & 37.7 & 78.4 & \scnd{56.8} & \scnd{92.2} & \scnd{29.9} & \scnd{69.1} & \scnd{22.8} & \scnd{75.4} & 42.5 & \scnd{82.8} \\
\oursrow DA3 + \ours & \bestc{31.0} & \bestc{84.7} & \scnd{94.7} & \scnd{99.4} & \scnd{45.1} & \bestc{86.5} & \bestc{59.1} & \bestc{92.9} & \bestc{36.9} & \bestc{69.9} & \bestc{26.2} & \bestc{78.2} & \bestc{48.8} & \bestc{85.3} \\
\midrule
\emph{Depth: $\delta_{1.25}$ (\%) and AbsRel} & $\delta_{1.25}\mathord{\uparrow}$ & AbsRel$\downarrow$ & $\delta_{1.25}\mathord{\uparrow}$ & AbsRel$\downarrow$ & $\delta_{1.25}\mathord{\uparrow}$ & AbsRel$\downarrow$ & $\delta_{1.25}\mathord{\uparrow}$ & AbsRel$\downarrow$ & $\delta_{1.25}\mathord{\uparrow}$ & AbsRel$\downarrow$ & $\delta_{1.25}\mathord{\uparrow}$ & AbsRel$\downarrow$ & $\delta_{1.25}\mathord{\uparrow}$ & AbsRel$\downarrow$ \\
\midrule
DA3-Giant-1.1~\cite{lin2025da3} & \scnd{93.9} & 0.056 & \bestc{99.4} & \scnd{0.009} & \bestc{99.7} & \scnd{0.016} & 96.7 & \scnd{0.050} & \scnd{87.8} & 0.109 & 94.9 & \scnd{0.086} & 95.4 & 0.054 \\
DA3-FT & \scnd{93.9} & \scnd{0.054} & \scnd{99.3} & \bestc{0.008} & \bestc{99.7} & \bestc{0.014} & \bestc{97.6} & \bestc{0.036} & \bestc{88.8} & \scnd{0.107} & \scnd{95.1} & 0.089 & \scnd{95.7} & \scnd{0.051} \\
\oursrow DA3 + \ours & \bestc{94.5} & \bestc{0.052} & \scnd{99.3} & \scnd{0.009} & \scnd{99.4} & 0.023 & \scnd{97.1} & \bestc{0.036} & \bestc{88.8} & \bestc{0.105} & \bestc{96.4} & \bestc{0.057} & \bestc{95.9} & \bestc{0.047} \\
\bottomrule
\end{tabular}\end{adjustbox}
\end{table}

\section{Evaluation protocols}
\label{sec:s:protocol}

\paragraph{Six-dataset suite.}
For Tabs.~\labelcref{tab:suite}, \labelcref{tab:ablation}, \labelcref{tab:da3transfer}, and~\labelcref{tab:upsample} of the main paper, we evaluate on a fixed manifest of 67 scenes with ten frames each: 7 from 7 Scenes, 9 NRGBD, 13 ETH3D, 14 DyCheck, 16 Sintel-clean, and 8 TUM-Dyn.
Sintel and ETH3D use the released \vggto frame lists; the others use fixed selections (the DA3 7 Scenes subset, all NRGBD scenes, DyCheck camera~0, and eight timestamp-matched TUM sequences).
All models receive the same frames in the same order.
Pose AUC follows the \vggto angular histogram over all 45 pairs per scene, with the pair error taken as the larger of the rotation and translation-direction errors.
Depth uses finite GT in $(0.1,100)$\,m; each prediction is scaled to the GT by the median ratio, clipped to $[0.1,100]$\,m, and then aligned per frame by scale and shift.
Scores are averaged over frames within a scene and then equally over scenes.
Six Sintel frames have no valid depth and are therefore used for pose evaluation only.

\paragraph{Boundary benchmark.}
For \cref{tab:edge} of the main paper, we evaluate on 109 ten-frame sequences from Sintel, ETH3D, DynamicReplica (test and validation), and Hypersim, with all 45 pairs per sequence.
Images use the aspect-preserving 416-budget preprocessing of \vggto with bicubic resizing; the backbone runs in BF16 and the heads in FP32.
Depth is bilinearly resized (with antialiasing) to the GT resolution and aligned per frame by median-based scale and shift over GT depth in $(0.1,100)$; pose AUC uses $1\dg$ bins.

\par\addvspace{5pt}\noindent
\begin{minipage}{\linewidth}
\captionsetup{type=table}
\caption{\textbf{Resource cost of \ours and pixel--patch interfaces.} Module-level profile behind \cref{sec:exp:cost} of the main paper on four $416{\times}416$ views against \vggto-1B, with controlled TNT-style adaptations. Time is the median of three 25-iteration runs; memory is peak allocated CUDA memory (backward uses activation checkpointing without an optimizer step).}
\label{tab:s:cost}
\centering\pvgtTableFont
\renewcommand{\arraystretch}{0.95}
\setlength{\tabcolsep}{2.3pt}
\begin{tabular*}{\linewidth}{@{\extracolsep{\fill}}lrrrrr@{}}
\toprule
\multirow{2}{*}[-0.25ex]{Variant} & \multirow{2}{*}[-0.25ex]{Params (M)} & \multicolumn{2}{c}{Inference} & \multicolumn{2}{c}{Forward + backward} \\
\cmidrule(lr){3-4}\cmidrule(lr){5-6}
 & & Time (ms) & Mem.\ (GiB) & Time (ms) & Mem.\ (GiB) \\
\midrule
\multicolumn{6}{@{}l}{\emph{Local branch (four sites)}}\\
\ours & 0.325 & \scnd{16.98} & \scnd{0.559} & \scnd{64.37} & \scnd{1.593} \\
TNT-style, 256 states & 33.678 & 17.83 & 0.727 & 64.73 & 1.814 \\
TNT-style, 16 words & 2.160 & \bestc{3.23} & \bestc{0.305} & \bestc{19.11} & \bestc{0.877} \\
\midrule
\multicolumn{6}{@{}l}{\emph{Complete DINO encoder}}\\
Baseline & 303.154 & \bestc{19.38} & \bestc{1.828} & \bestc{90.84} & \bestc{2.520} \\
\ours & 303.479 & 33.44 & 2.284 & 129.55 & 3.413 \\
TNT-style, 256 states & 336.832 & 34.34 & 2.450 & 131.31 & 3.733 \\
TNT-style, 16 words & 305.314 & \scnd{24.61} & \scnd{1.875} & \scnd{113.39} & \scnd{2.970} \\
\midrule
\multicolumn{6}{@{}l}{\emph{Complete geometry model}}\\
Baseline & 1143.814 & \bestc{81.51} & \bestc{8.375} & \bestc{304.47} & \bestc{9.350} \\
\ours & 1153.331 & 102.03 & \scnd{8.494} & 378.29 & 10.338 \\
TNT-style, 256 states & 1186.684 & 103.11 & 8.679 & 378.54 & 10.521 \\
TNT-style, 16 words & 1155.165 & \scnd{92.84} & 8.533 & \scnd{359.10} & \scnd{10.080} \\
\bottomrule
\end{tabular*}
\end{minipage}\par

\par\addvspace{5pt}\noindent
\begin{minipage}{\linewidth}
\captionsetup{type=table}
\caption{\textbf{Using pixels better vs.\ adding pixels: per-dataset results.} Per-dataset breakdown of \cref{tab:upsample} of the main paper at the native 416 budget (10 frames per scene); $416{\to}480$ bicubically upsamples the 416-budget inputs without retraining.}
\label{tab:s:upsample}
\centering\pvgtTableFont
\renewcommand{\arraystretch}{0.95}
\setlength{\tabcolsep}{1.85pt}
\begin{adjustbox}{max width=\linewidth}\begin{tabular}{@{}lc *{6}{cc}@{}}
\toprule
\multirow{2}{*}[-0.25ex]{Method} & \multirow{2}{*}[-0.25ex]{Input} & \multicolumn{2}{c}{7 Scenes} & \multicolumn{2}{c}{NRGBD} & \multicolumn{2}{c}{ETH3D} & \multicolumn{2}{c}{DyCheck} & \multicolumn{2}{c}{Sintel} & \multicolumn{2}{c}{TUM-Dyn.}\\
\cmidrule(lr){3-4}\cmidrule(lr){5-6}\cmidrule(lr){7-8}\cmidrule(lr){9-10}\cmidrule(lr){11-12}\cmidrule(lr){13-14}
 & & @3\dg$\uparrow$ & AbsRel$\downarrow$ & @3\dg$\uparrow$ & AbsRel$\downarrow$ & @3\dg$\uparrow$ & AbsRel$\downarrow$ & @3\dg$\uparrow$ & AbsRel$\downarrow$ & @3\dg$\uparrow$ & AbsRel$\downarrow$ & @3\dg$\uparrow$ & AbsRel$\downarrow$ \\
\midrule
\vggto{} & 416 & 25.3 & 0.061 & \bestc{85.3} & 0.012 & \scnd{53.3} & \scnd{0.014} & \scnd{47.7} & 0.038 & 27.5 & 0.091 & 21.5 & 0.169 \\
\vggto{} & 416$\to$480 & \bestc{33.2} & 0.061 & \scnd{85.1} & \scnd{0.011} & 47.9 & 0.015 & 43.7 & \scnd{0.037} & 33.1 & \scnd{0.086} & \bestc{22.7} & 0.166 \\
\midrule
\ftbase & 416 & 24.6 & \scnd{0.058} & 84.0 & 0.013 & 49.2 & 0.015 & 44.9 & 0.040 & 27.4 & 0.113 & 21.4 & \scnd{0.121} \\
\ftbase & 416$\to$480 & \scnd{30.6} & \scnd{0.058} & 82.7 & 0.013 & 46.6 & 0.015 & 43.1 & 0.040 & \scnd{34.6} & 0.104 & 21.6 & 0.124 \\
\midrule
\oursrow \ours (ours) & 416 & 26.5 & \bestc{0.049} & 83.6 & \bestc{0.010} & \bestc{64.1} & \bestc{0.013} & \bestc{50.6} & \bestc{0.033} & \bestc{41.7} & \bestc{0.066} & \scnd{21.7} & \bestc{0.048} \\
\bottomrule
\end{tabular}\end{adjustbox}
\end{minipage}\par

\FloatBarrier

\begin{figure}[!t]
\vspace{-21pt}
\centering
\includegraphics[width=\linewidth,height=.875\textheight,keepaspectratio]{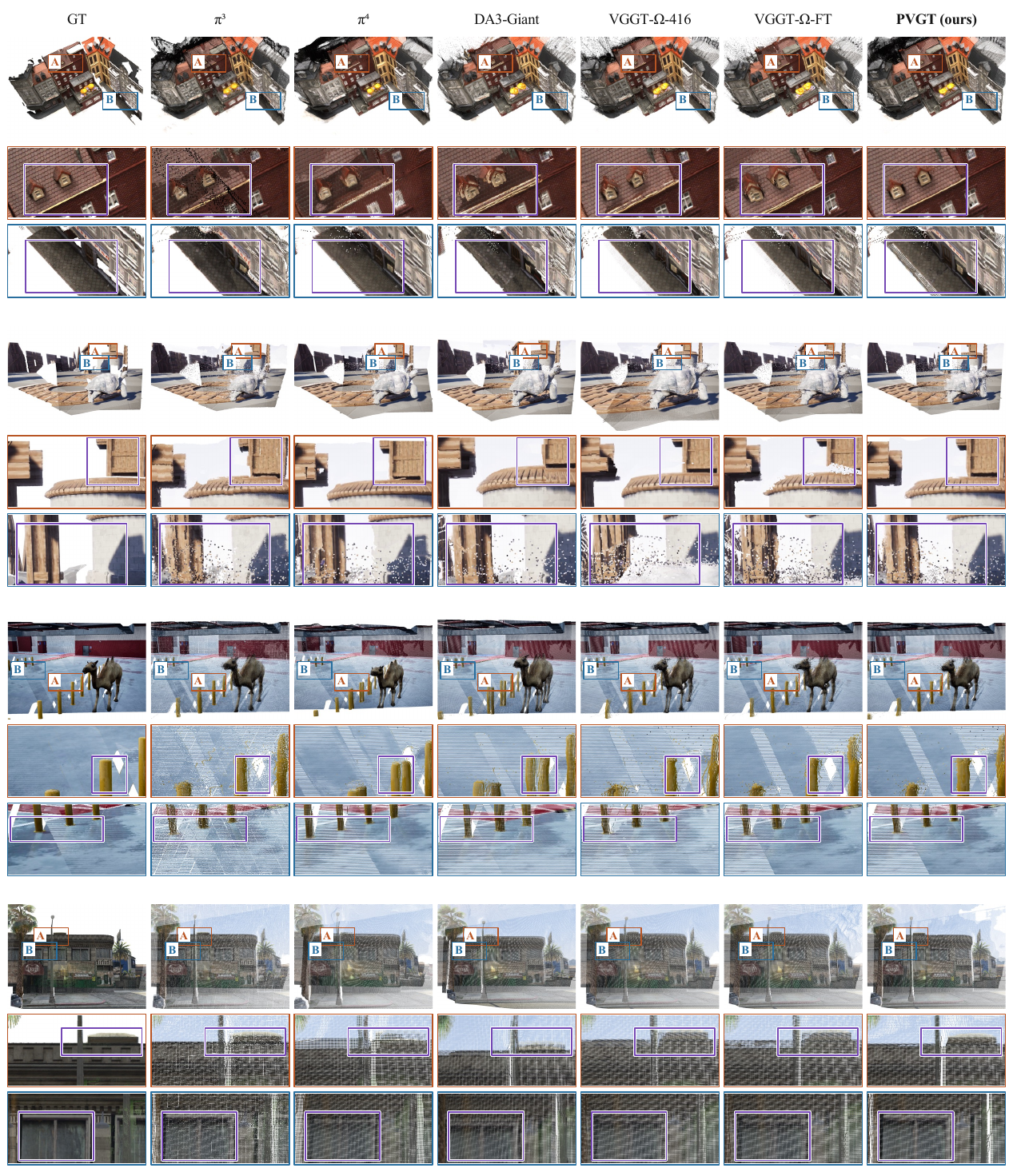}\vspace{-7pt}
\caption{\textbf{Additional point cloud comparisons.} Each group shows the $\mathrm{Sim}(3)$-aligned point cloud (top) and zoom-ins A and B (bottom) from a shared viewpoint, with boxes A and B marking the zoomed regions.}
\label{fig:s:pc}
\vspace{-7pt}
\end{figure}

\paragraph{Baseline runs.}
Rows marked $^\dagger$ evaluate released checkpoints under a common input policy: aspect ratio preserved, longest side 512 for patch size 16 and 518 for patch size 14, short side rounded to a patch multiple; RGB-only inference, FP32 weights with BF16 autocast, and each model's own normalization.
For \vggto-1B (416-Reproduction), ``416'' names the training recipe; its input follows the same policy.

\paragraph{DA3 benchmark.}
For \cref{tab:da3} of the main paper, we keep the dataset-specific selection and scoring of DA3~\cite{lin2025da3}: DTU64 for pose and the 22-scan DTU split for reconstruction.
Network inference is RGB-only, DA3-Giant cameras use its default camera decoder, and reconstruction fuses the predicted depth and cameras.

\clearpage

\section{Additional results}
\label{sec:s:results}

\cref{tab:s:da3transfer,tab:s:cost,tab:s:upsample} give the per-dataset results behind \cref{tab:da3transfer} of the main paper, the encoder- and branch-level costs behind \cref{sec:exp:cost} of the main paper, and the per-dataset results behind \cref{tab:upsample} of the main paper, respectively.
\cref{fig:s:pc} extends the point-cloud comparison of \cref{fig:exp:clouds} of the main paper, and \cref{fig:s:large,fig:s:close} show further reconstructions of \ours \mbox{on large scenes and close-up views.}

\begin{pvgtinlineFigure}
\centering
\includegraphics[width=\linewidth,height=0.85\textheight,keepaspectratio]{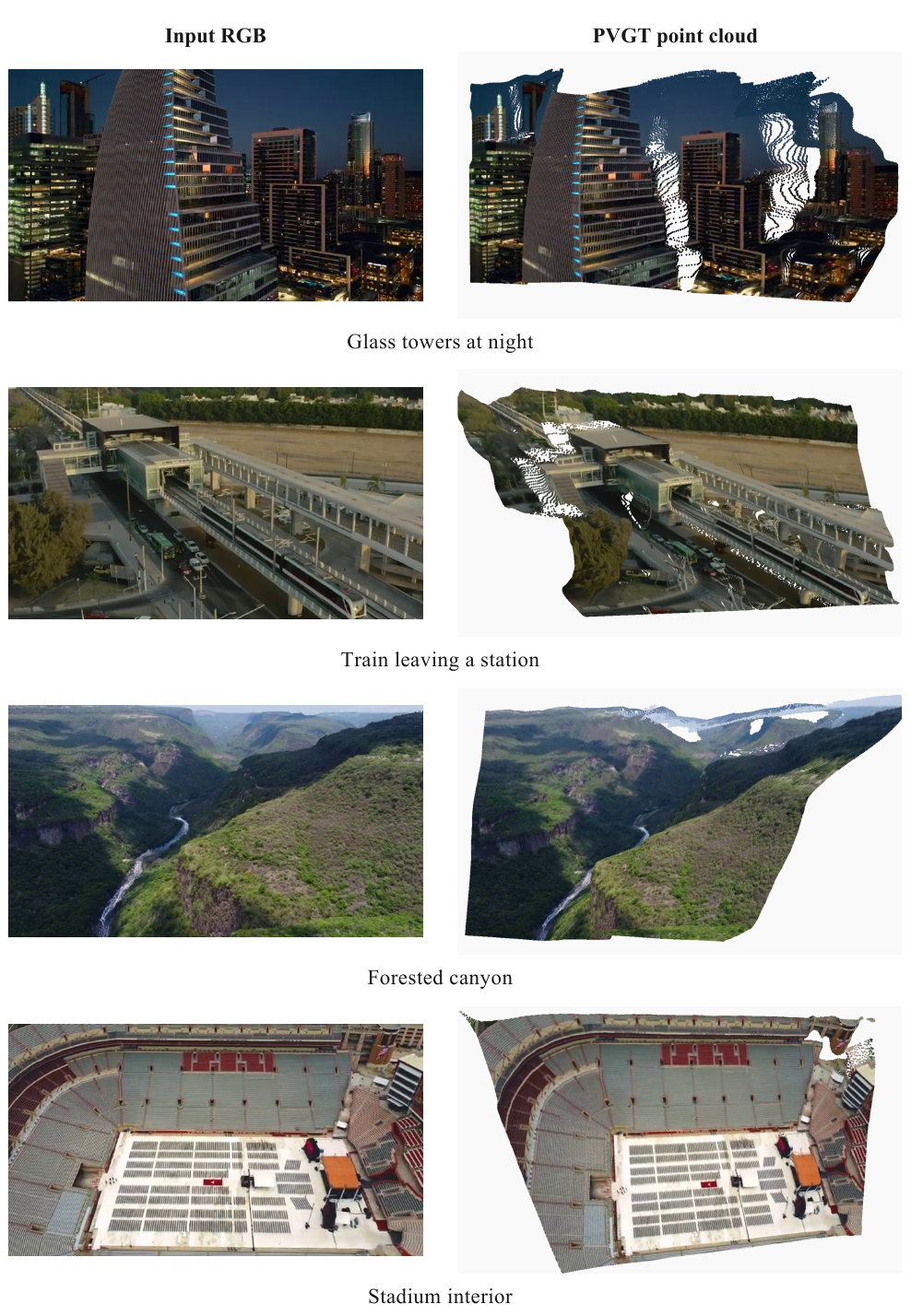}
\caption{\textbf{Reconstructions of large scenes.} Input view (left) and point cloud predicted by \ours (right).}
\label{fig:s:large}
\end{pvgtinlineFigure}

\begin{figure}[p]
\centering
\includegraphics[width=\linewidth,height=0.947\textheight,keepaspectratio]{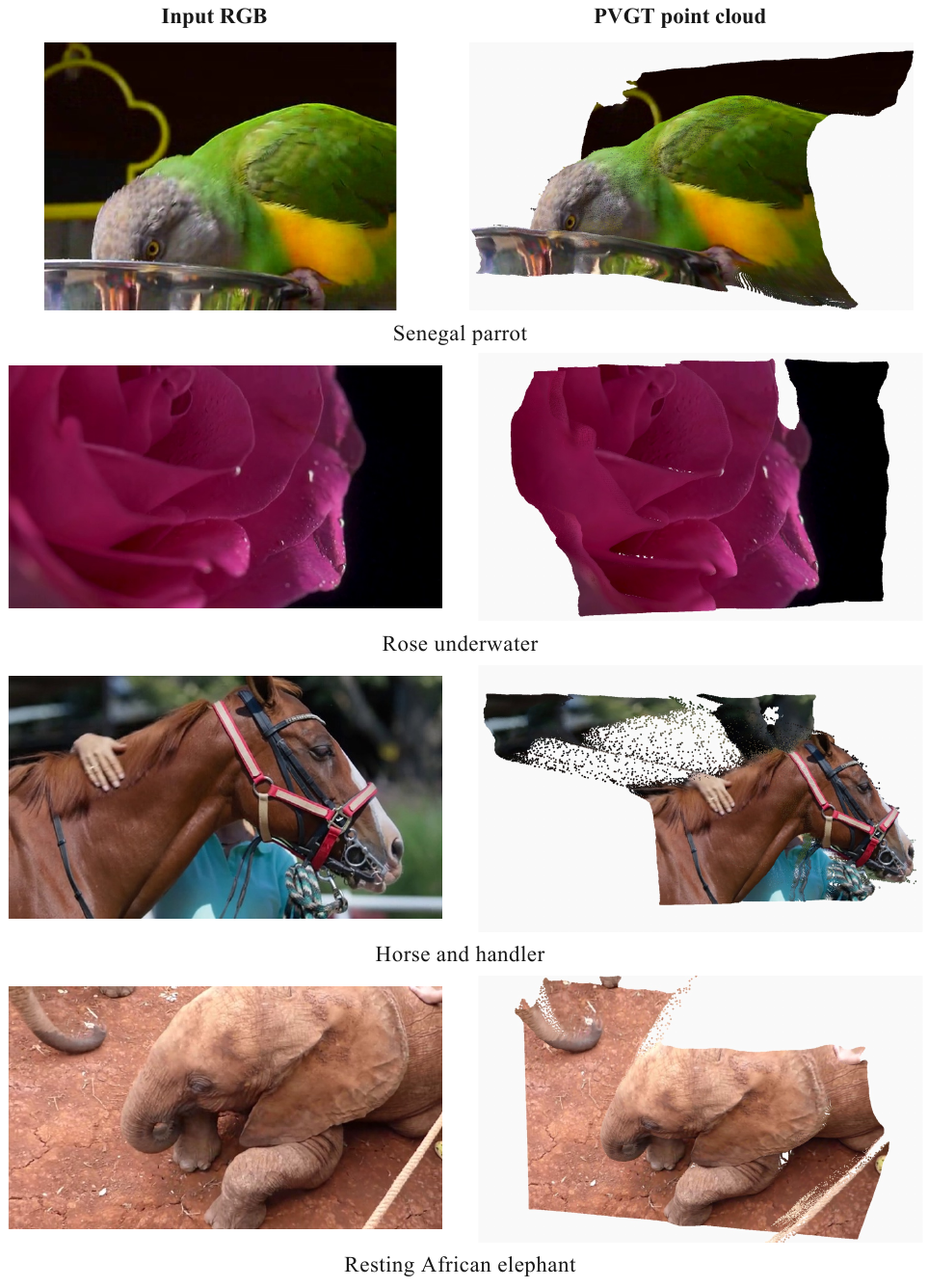}
\caption{\textbf{Reconstructions of close-up views.} Input view (left) and point cloud predicted by \ours (right).}
\label{fig:s:close}
\end{figure}

\endgroup

\clearpage
\setlength{\bibsep}{0.9pt plus 0.4pt minus 0.4pt}
\bibliographystyle{plainnat}
\bibliography{pvgt/refs,pvgt/datasets}
\end{document}